\pdfoutput=1

\documentclass{article}

\usepackage{microtype}
\usepackage{graphicx}
\usepackage{subcaption}
\usepackage{array}
\usepackage{booktabs}
\usepackage[table]{xcolor}
\usepackage{arydshln}
\usepackage{tikz}
\usepackage{hyperref}

\usepackage[preprint]{icml2027}
\hypersetup{pdfsubject={Preprint}}

\usepackage{amsmath}
\usepackage{amssymb}
\usepackage{mathtools}
\usepackage{amsthm}
\usepackage{multirow}
\usepackage{stfloats}

\icmltitlerunning{EchoMem: Evaluating Implicit Associations in Long-Term Conversational Assistants}

\begin{document}

\twocolumn[
\icmltitle{EchoMem: Evaluating Implicit Associations\texorpdfstring{\\}{ }in Long-Term Conversational Assistants}

\icmlsetsymbol{equal}{*}
\icmlsetsymbol{corresponding}{\ensuremath{\dagger}}
\begin{icmlauthorlist}
\icmlauthor{Ruofan Hu}{zju,netease,equal}
\icmlauthor{Weijie Chen}{netease,equal}
\icmlauthor{Rongsheng Zhang}{zju,netease}
\icmlauthor{Yidan Lin}{netease}
\ificmlshowauthors\\\fi
\icmlauthor{Shengyang Xu}{zju}
\icmlauthor{Tangjie Lv}{netease}
\icmlauthor{Tao Jin}{zju}
\icmlauthor{Zhou Zhao}{zju,corresponding}
\end{icmlauthorlist}

\icmlaffiliation{zju}{Zhejiang University\enspace}
\icmlaffiliation{netease}{Fuxi AI Lab, Netease Inc}

\icmlcorrespondingauthor{Zhou Zhao\textsuperscript{\ensuremath{\dagger}}}{zhaozhou@zju.edu.cn}

\icmlkeywords{Long-Term Conversational Memory, Implicit Memory Adaptation, Benchmark, Large Language Models}

\vskip 0.3in
]

\printAffiliationsAndNotice{%
  \raggedright
  \hspace*{\dimexpr\footnotesep-1.8em\relax}%
  \icmlEqualContribution\unskip. Ruofan Hu: \texttt{ruofanhu@zju.edu.cn}.\\
}

\begin{abstract}
Memory systems help conversational assistants personalize responses using past interactions. However, the connection between a past memory and the current request is often unstated. This unstated connection is known as an \emph{implicit association}. Existing benchmarks cover a limited range of implicit association types. They also provide limited evaluation across the memory pipeline. To address these gaps, we introduce \textbf{EchoMem}, a benchmark of 1,309 instances with conversation histories up to 193K tokens. Drawing on regulatory focus theory, EchoMem organizes implicit associations into constraint-oriented ($\mathcal{C}$) and optimization-oriented ($\mathcal{O}$) categories across nine subtypes. Each instance pairs a current request with a target memory and a bridging relation that explains why the memory should inform the response. For evaluation, instance-specific rubrics score end-to-end responses, while stage-wise metrics assess memory retention, delivery, and utilization. We evaluate 11 systems spanning four memory architecture families. On average, systems retain $98.1\%$ of eligible target memories in the store but achieve an effective delivery rate of only $52.4\%$. Even after full delivery, memories are not always effectively utilized, with $\mathcal{C}$ associations achieving higher utilization than $\mathcal{O}$ associations. Our code and benchmark are available at \mbox{{\urlstyle{same}\url{https://github.com/Collab-Gen/EchoMem}}}.
\end{abstract}

\section{Introduction}
\label{sec:introduction}
\begin{figure}[!t]
\centering
\includegraphics[width=\columnwidth]{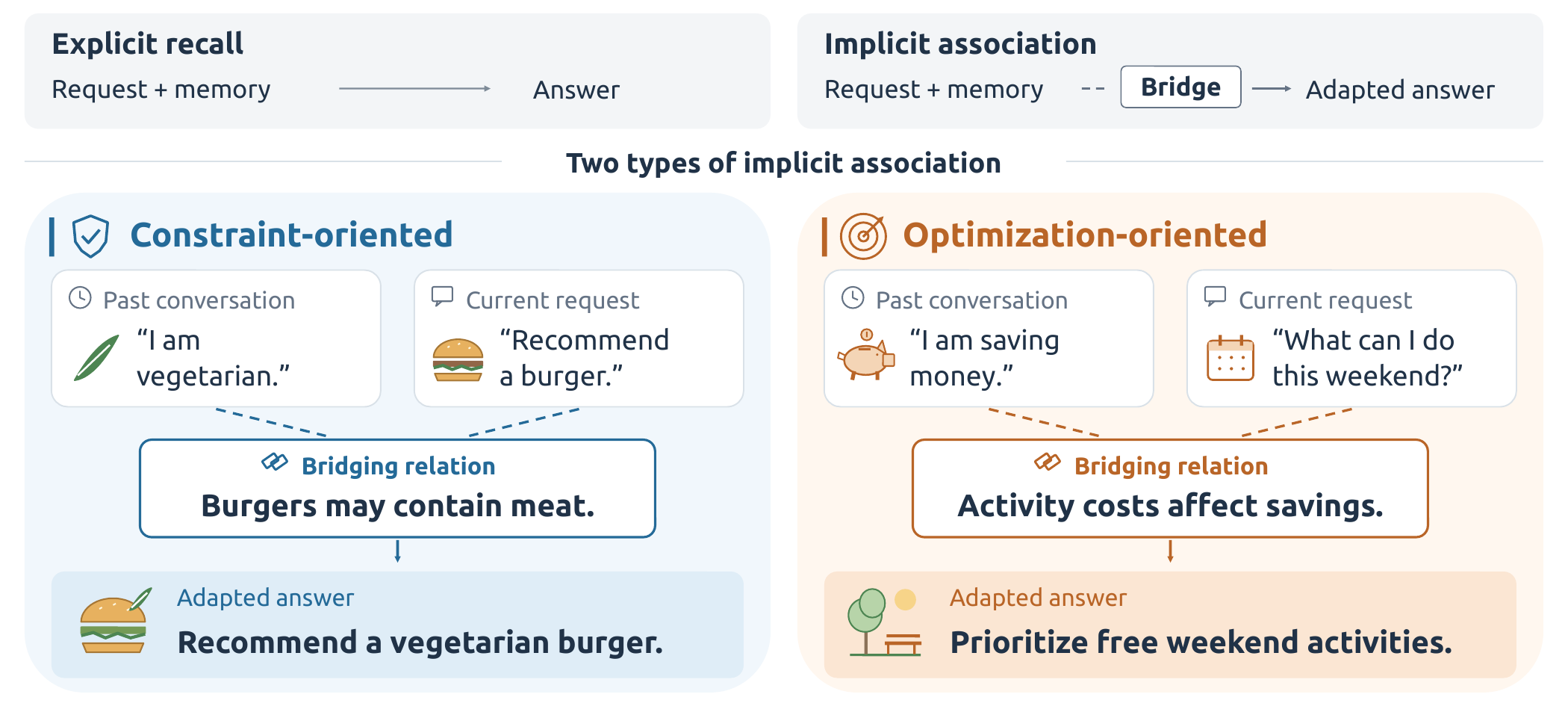}
\caption{Explicit recall retrieves information specified by the request. In implicit association, the assistant infers a bridging relation to guide the answer. In the examples, the answer respects a dietary constraint ($\mathcal{C}$) or supports a savings goal ($\mathcal{O}$).}
\label{fig:intro-concept}
\vspace{-10pt}
\end{figure}

When seeking advice on everyday plans, users expect AI assistants to build on past conversations without repeated explanations~\citep{akbulut2026tailored,yu2026pragma,guo2026realpref}. Long-term memory supports this continuity by storing and organizing information from past interactions~\citep{packer2023memgpt,chhikara2025mem0,xu2022beyondgoldfish,zhong2024memorybank}. The stored information can be used for explicit recall or implicit association. Explicit recall retrieves information specified by the request, such as the user's dietary restrictions. In implicit association, the relation between the current request and historical information is unstated. The assistant must infer this bridging relation using background knowledge or contextual reasoning. As Figure~\ref{fig:intro-concept} illustrates, if a user previously mentioned being vegetarian and later asks for a burger recommendation, the assistant should suggest a vegetarian option because burgers may contain meat. Similarly, when a user who mentioned saving money asks about weekend plans, the assistant should suggest free activities to limit costs.

\begin{table*}[t]
\newcommand{\BenchmarkCheck}{%
  \tikz[x=1pt,y=1pt,baseline=.8pt,line width=.72pt,line cap=round,line join=round]{%
    \path[use as bounding box] (0,0) rectangle (8,6.5);
    \draw[black!90] (1,3.45) -- (3.05,1.45) -- (7,5.65);
  }%
}
\newcommand{\BenchmarkCross}{%
  \tikz[x=1pt,y=1pt,baseline=.8pt,line width=.72pt,line cap=round]{%
    \path[use as bounding box] (0,0) rectangle (8,6.5);
    \draw[black!55] (2.25,1.8) -- (5.75,5.3) (2.25,5.3) -- (5.75,1.8);
  }%
}
\centering
\small
\setlength{\tabcolsep}{4pt}
\renewcommand{\arraystretch}{0.89}
\setlength{\dashlinedash}{1.2pt}
\setlength{\dashlinegap}{1.8pt}
\caption{Comparison of conversational memory benchmarks (Appendix~\ref{app:benchmark_comparison}). \textbf{Types} counts implicit association categories (N/A if none). \textbf{Grounding} extracts memories from existing dialogues. \textbf{Filtering} checks memory benefit in construction. \textbf{Rubrics} denotes instance-specific graded criteria. \textbf{Families} counts tested architecture families. \textbf{Retention}, \textbf{Delivery}, and \textbf{Utilization} assess storage, retrieval, and downstream use.}
\label{tab:benchmark-comparison}
\begin{tabular*}{\textwidth}{@{\extracolsep{\fill}}lcccccccc@{}}
\toprule
\multirow{2.4}{*}{Benchmark} & Taxonomy & \multicolumn{3}{c}{Construction} & \multicolumn{4}{c}{Evaluation} \\
\cmidrule(lr){2-2}\cmidrule(lr){3-5}\cmidrule(lr){6-9}
& Types & Grounding & Filtering & Rubrics & Families & Retention & Delivery & Utilization \\
\midrule
\mbox{LoCoMo} & {\color{black!45}N/A} & \BenchmarkCheck & \BenchmarkCross & \BenchmarkCross & 2 & \BenchmarkCross & \BenchmarkCheck & \BenchmarkCheck \\
\mbox{LongMemEval} & {\color{black!45}N/A} & \BenchmarkCross & \BenchmarkCross & \BenchmarkCross & 2 & \BenchmarkCross & \BenchmarkCheck & \BenchmarkCheck \\
\noalign{\vskip 2pt}
\arrayrulecolor{black!35}\hdashline\arrayrulecolor{black}
\noalign{\vskip 2pt}
\mbox{LoCoMo-Plus} & 4 & \BenchmarkCross & \BenchmarkCross & \BenchmarkCross & 2 & \BenchmarkCross & \BenchmarkCross & \BenchmarkCross \\
\mbox{Keep It InMind} & {\color{black!45}N/A} & \BenchmarkCross & \BenchmarkCross & \BenchmarkCross & 4 & \BenchmarkCheck & \BenchmarkCheck & \BenchmarkCheck \\
\mbox{LoCoMo-Conv} & {\color{black!45}N/A} & \BenchmarkCheck & \BenchmarkCross & \BenchmarkCross & 3 & \BenchmarkCross & \BenchmarkCheck & \BenchmarkCheck \\
\mbox{UtilMem} & {\color{black!45}N/A} & \BenchmarkCross & \BenchmarkCheck & \BenchmarkCross & 4 & \BenchmarkCross & \BenchmarkCheck & \BenchmarkCheck \\
\mbox{Mem2ActBench} & {\color{black!45}N/A} & \BenchmarkCross & \BenchmarkCheck & \BenchmarkCross & 3 & \BenchmarkCross & \BenchmarkCross & \BenchmarkCheck \\
\textbf{EchoMem} & \textbf{9} & \BenchmarkCheck & \BenchmarkCheck & \BenchmarkCheck & \textbf{4} & \BenchmarkCheck & \BenchmarkCheck & \BenchmarkCheck \\
\bottomrule
\end{tabular*}
\end{table*}

Early benchmarks for conversational memory emphasized explicit recall~\citep{maharana2024locomo,wu2025longmemeval}. Recent work has extended this scope to implicit association~\citep{li2026keepitinmind,li2026locomoplus,qing2026utilmem,chang2026locomoconv} and memory use in tool-based tasks~\citep{shen2026mem2actbench}. However, as shown in Table~\ref{tab:benchmark-comparison}, these benchmarks face three limitations. First, existing taxonomies provide limited coverage of implicit association types. Second, few benchmarks extract target memories from existing dialogues, check whether those memories improve answers, and build a rubric for each request. Finally, they offer limited coverage of memory architectures and evaluation metrics. Memory construction, retrieval and delivery, utilization, and end-to-end performance are not consistently assessed together.

To address these limitations, we introduce EchoMem, a benchmark for implicit association in long-term conversations. Drawing on \emph{regulatory focus theory}~\citep{higgins1997beyond}, EchoMem classifies implicit associations into constraint-oriented ($\mathcal{C}$) and optimization-oriented ($\mathcal{O}$) categories based on omission consequences. $\mathcal{C}$ associations require responses to satisfy user safety, health, or social norms. Omitting the memory may lead to incorrect or harmful advice. They include taxonomic~\citep{miller1994wordnet}, causal~\citep{cheng1997causation}, and normative~\citep{brown1987politeness}. $\mathcal{O}$ associations help align responses with the user's needs. Without the memory, an answer may remain correct but less personalized. The six types are state, goal, value, experience~\citep{li2026locomoplus}, preference, and relationship~\citep{brown1987politeness}.

Guided by this taxonomy, EchoMem constructs instances from pre-existing simulated conversations~\citep{tavakoli2025beam}. For each target memory extracted from a conversation, EchoMem generates a request that leaves the memory unstated and defines a bridging relation specifying how the memory should inform the answer. EchoMem screens requests for explicit clues to the target memory. To verify the benefit of memory, answers generated with and without the target memory are compared, and only requests showing improved adaptation are retained. For each retained request, EchoMem constructs a dynamic rubric to score target association and action integration. EchoMem contains 1,309 instances with histories up to 193K~tokens.

We evaluate 11 memory systems across four architecture families using stage-wise metrics for memory retention, delivery, and utilization. On average, systems retain 98.1\% of eligible target memories in the store but achieve an effective delivery rate of only 52.4\%. By architecture, the schema-based PersonaMem-v2, which maintains a persistent user profile, leads in delivery. Some progressive disclosure systems also perform well, whereas graph-based systems show no consistent advantage and the RAG baseline ranks last. Moreover, memory utilization under full delivery is higher for $\mathcal{C}$ than $\mathcal{O}$ associations. These findings inform the design of memory systems for implicit association, and we summarize our contributions as follows:
\begingroup
\setlength{\leftmargini}{1em}
\begin{itemize}
\item We introduce a taxonomy of nine implicit association types organized into constraint-oriented and optimization-oriented categories.
\item We construct EchoMem from existing long-term conversations, verifying memory benefits and generating dynamic rubrics for each request.
\item We evaluate 11 systems across four memory architecture families, revealing gaps in memory construction, retrieval and delivery, and utilization.
\end{itemize}
\endgroup

\section{Related Work}
\label{sec:related_work}

\begin{figure*}[t]
\centering
\includegraphics[width=0.96\textwidth]{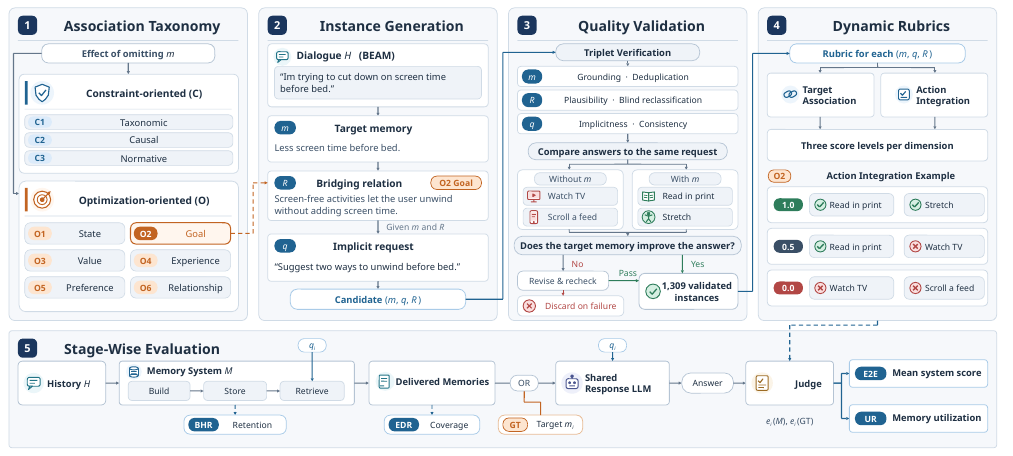}
\vspace{-2mm}
\input{figures/framework/echomem-framework-v10-caption.tex}
\label{fig:framework}
\vspace{-2mm}
\end{figure*}

\paragraph{Long-Term Conversational Memory Architectures.}
Existing memory architectures differ in how they organize and retrieve dialogue.
Vanilla RAG retrieves relevant turns or chunks directly from the source dialogue~\citep{lewis2020retrieval}.
Schema-based memory distills dialogue into concise facts with structured fields, such as entity labels and tags, as in Mem0~\citep{chhikara2025mem0,li2026lycheememory,jiang2025personamemv2}.
Graph-based memory connects extracted facts and entities through edges, retrieving via neighborhood expansion, as in DescGraph~\citep{chhikara2025mem0,hu2026doesmemoryneedgraphs}, multi-hop search~\citep{gutierrez2024hipporag,gutierrez2025hipporag2,zhu2026memhop}, or temporal agentic traversal~\citep{banerjee2026apexmem}.
Finally, progressive disclosure organizes dialogue into multi-level summaries and details~\citep[cf.][for visual RAG]{hu2026docrefrag}, disclosing finer details as needed, as in Infini Memory~\citep{yue2026hypermem,tencentcloud2026agentmemory,ji2026infinimemory}.\looseness=-1

\paragraph{Long-Term Conversational Memory Benchmarks.}
Early memory benchmarks test explicit recall across sessions, including information updates~\citep{maharana2024locomo,wu2025longmemeval}. MemoryAgentBench, BEAM, and AMemGym test incremental interactions and longer contexts~\citep{hu2026memoryagentbench,tavakoli2025beam,cheng2026amemgym}, while Memora tests avoiding outdated memories~\citep{uddin2026memora}. Other benchmarks study implicit adaptation, from non-declarative priming in ImplicitMemBench~\citep{qin2026implicitmembench} to unstated conversational cues~\citep{zhao2025prefeval,from_facts_to_insights,hu2026cuemem}. Keep It InMind formalizes knowledge bridges~\citep{li2026keepitinmind}, and LoCoMo-Plus distinguishes causal, state, goal, and value memory~\citep{li2026locomoplus}. UtilMem tests distributed evidence integration~\citep{qing2026utilmem}, and LoCoMo-Conv uses conversational queries~\citep{chang2026locomoconv}. Beyond dialogue, Mem2ActBench and LongMemEval-V2 test memory for tool arguments and environment experience~\citep{shen2026mem2actbench,wu2026longmemevalv2}.\looseness=-1

\section{EchoMem Benchmark Design}
\label{sec:benchmark}

Figure~\ref{fig:framework} illustrates the overall framework of EchoMem, spanning benchmark construction (\S\ref{sec:taxonomy}--\S\ref{sec:validation}) and multi-stage evaluation (\S\ref{sec:rubrics}--\S\ref{sec:metrics}).

\subsection{Implicit Association Taxonomy}
\label{sec:taxonomy}

In implicit association, historical user information has an unstated connection to the current user request. Following \citet{li2026keepitinmind}, we formalize each instance as a triplet $(m, q, R)$, where $m$ is a target memory in the conversation history, $q$ is a subsequent request that does not explicitly mention $m$, and $R$ is a bridging relation explaining why $m$ should inform the answer.

Drawing on \emph{regulatory focus theory}~\citep{higgins1997beyond,higgins1998promotion}, EchoMem classifies implicit associations into constraint-oriented ($\mathcal{C}$) and optimization-oriented ($\mathcal{O}$) categories based on the consequences of omitting $m$ (Figure~\ref{fig:framework}, Panel 1). In $\mathcal{C}$ associations, $R$ explains why the response must satisfy user safety, health, or social norms related to $m$. Omitting $m$ may lead to incorrect or harmful advice. EchoMem further distinguishes three constraint-oriented types based on how constraints are triggered. \textbf{Taxonomic ($\mathcal{C}_1$)} associations involve category membership or part--whole relations~\citep{miller1994wordnet}. \textbf{Causal ($\mathcal{C}_2$)} associations capture cause-and-effect relations between actions and conditions~\citep{cheng1997causation}, while \textbf{normative ($\mathcal{C}_3$)} associations reflect sociocultural obligations or conventions~\citep{brown1987politeness}.

In $\mathcal{O}$ associations, $R$ specifies how $m$ should guide the response when $q$ admits multiple valid answers. Omitting $m$ may leave the response correct but less personalized. EchoMem distinguishes six optimization-oriented types based on how $m$ guides the response~\citep{li2026locomoplus,brown1987politeness}. \textbf{State ($\mathcal{O}_1$)} concerns which options are feasible under current conditions, while \textbf{goal ($\mathcal{O}_2$)} and \textbf{value ($\mathcal{O}_3$)} guide trade-offs based on desired outcomes and priorities, respectively. \textbf{Experience ($\mathcal{O}_4$)} and \textbf{preference ($\mathcal{O}_5$)} inform content choices based on prior events and personal tastes or habits, respectively. \textbf{Relationship ($\mathcal{O}_6$)} guides communication and interaction arrangements based on interpersonal context.

This taxonomy provides a unified framework for benchmark construction and system evaluation. The nine association types guide instance generation (\S\ref{sec:generation}) and inform response requirements in dynamic rubrics (\S\ref{sec:rubrics}). Comparing performance across $\mathcal{C}$ and $\mathcal{O}$ associations reveals differences that aggregate scores may obscure. Detailed definitions and examples for each type are in Appendix~\ref{app:taxonomy}.

\subsection{Instance Generation}
\label{sec:generation}

Unlike prior work that synthesizes conversations around predefined evaluation targets~\citep{li2026locomoplus,from_facts_to_insights}, EchoMem extracts target memories from existing conversations and generates requests from them (Figure~\ref{fig:framework}, Panel 2). Synthesizing dialogues around predefined targets can implant or repeat relevant clues across turns, making target memories artificially easy to retrieve. We therefore adopt persona-driven synthetic dialogues $\mathcal{H}$ from BEAM~\citep{tavakoli2025beam}, generated independently of our targets, as conversation histories (Appendix~\ref{app:segments}).

For each segment $\mathcal{H}$, we use DeepSeek-V4.1-Flash~\citep{deepseek_v4} to identify candidate user information and assign an association type following \S\ref{sec:taxonomy}. Each candidate is summarized into a target memory $m$, with the original utterances retained as supporting evidence. Based on the assigned type, a bridging relation $R$ is constructed to specify how $m$ should inform the answer. Given $m$ and $R$, we generate a subsequent request $q$ that does not explicitly mention $m$ but requires it for an appropriate response. The resulting candidate triplets $(m, q, R)$ then undergo quality validation (\S\ref{sec:validation}).

\subsection{Quality Validation}
\label{sec:validation}

Each candidate triplet $(m, q, R)$ is validated across all three components before inclusion in EchoMem (Figure~\ref{fig:framework}, Panel 3). For the target memory $m$, EchoMem matches the supporting evidence against the source dialogue to exclude unsupported candidates. Near-duplicate memories are also removed so that each fact is tested only once. For the bridging relation $R$, we use DeepSeek-V4.1-Flash to check plausibility and reclassify its association type without the initial label. Mislabeled instances are corrected, and implausible relations are discarded.

For the request $q$, rule-based checks and model judgment exclude explicit clues to $m$. We also check $q$ against the user background and timeline to exclude outdated or conflicting requests. Finally, to verify memory benefit, responses generated with and without $m$ are compared. EchoMem retains only requests where $m$ helps satisfy $\mathcal{C}$ constraints or align with $\mathcal{O}$ needs. Failed candidates are revised and rechecked, and those that still fail are discarded. The resulting benchmark comprises 1,309 instances with conversation histories $\mathcal{H}$ ranging from 18K to 193K tokens (Appendix~\ref{app:validation}).

\subsection{Dynamic Rubrics and End-to-End Evaluation}
\label{sec:rubrics}

Explicit recall questions typically ask for specific facts, such as an address or a phone number~\citep{maharana2024locomo}. In contrast, implicit association requests are often open-ended and admit multiple valid answers. For example, a response can account for $m$ without explicitly mentioning it. Generic scoring criteria struggle to capture both this diversity and instance-specific requirements~\citep{li2026locomoplus,kim2024prometheus,zhang2026dynsess}. Moreover, a response may recognize $m$ without fully applying it, which a single binary score cannot capture~\citep{li2026keepitinmind}.

To address these challenges, EchoMem introduces instance-specific dynamic rubrics (Figure~\ref{fig:framework}, Panel 4). Each rubric evaluates answer adaptation on \textbf{target association} and \textbf{action integration}. Target association assesses whether the response correctly relates $m$ to $q$, while action integration examines whether the response adjusts its recommendations, options, or arrangements accordingly. For each triplet $(m, q, R)$, we generate one criterion per dimension across three score levels of full credit ($1.0$), partial credit ($0.5$), and zero credit ($0.0$). Each level includes a description of its scoring conditions and illustrative response examples (see Appendix~\ref{app:rubrics} for rubric details).

We use these rubrics to evaluate the end-to-end performance of each memory system $\mathcal{M}$. For each instance $i$ with request $q_i$, a shared response model generates an answer from the memories delivered by $\mathcal{M}$. A judge model scores the response on both dimensions, and their mean defines the instance score $e_i(\mathcal{M}) \in [0, 1]$. Averaging $e_i(\mathcal{M})$ over all $N$ instances and scaling to $[0, 100]$ yields the \textbf{End-to-End Score (E2E)}:
\begin{equation}
\mathrm{E2E}(\mathcal{M}) = \frac{100}{N}\sum_{i=1}^{N} e_i(\mathcal{M}).
\end{equation}

\begin{table*}[t]
\centering
\footnotesize
\setlength{\tabcolsep}{2pt}
\setlength{\dashlinedash}{1.2pt}
\setlength{\dashlinegap}{1.8pt}
\caption{Results on the 1,006-instance EchoMem evaluation set. BHR, EDR, and UR are percentages; E2E and $\mathcal{C}_1$--$\mathcal{O}_6$ category scores use a 0--100 scale. Bold marks the best overall EDR and E2E among the 11 systems ($p < 0.01$ vs.\ runner-up via paired bootstrap; 95\% CIs in Appendix~\ref{app:system_cis}). UR uses each system's own fully delivered subset. Average weights the 11 systems equally. GT is the reference condition, with BHR, EDR, and UR set to 100 by definition.}
\label{tab:main_system}
\begin{tabular*}{\textwidth}{@{\extracolsep{\fill}}l*{4}{r}!{\hspace{6pt}}*{3}{r}!{\hspace{6pt}}*{6}{r}@{}}
\toprule
\multirow{2.4}{*}{System} & \multicolumn{4}{c}{Overall Performance} & \multicolumn{3}{c}{Constraint-Oriented} & \multicolumn{6}{c}{Optimization-Oriented} \\
\cmidrule(lr){2-5}\cmidrule(lr){6-8}\cmidrule(lr){9-14}
& BHR & EDR & UR & \textbf{E2E} & $\mathcal{C}_1$ & $\mathcal{C}_2$ & $\mathcal{C}_3$ & $\mathcal{O}_1$ & $\mathcal{O}_2$ & $\mathcal{O}_3$ & $\mathcal{O}_4$ & $\mathcal{O}_5$ & $\mathcal{O}_6$ \\
\midrule
\cellcolor{black!7}{\bfseries RAG} & \multicolumn{13}{c}{} \\
Vanilla RAG & 100.0 & 34.2 & 93.0 & 41.0 & 27.0 & 66.5 & 46.9 & 40.7 & 27.6 & 55.0 & 56.2 & 38.4 & 46.6 \\
\arrayrulecolor{black!35}\hdashline\arrayrulecolor{black}
\cellcolor{black!7}{\bfseries Schema-based memory} & \multicolumn{13}{c}{} \\
Mem0 & 94.3 & 52.3 & 88.7 & 46.6 & 41.0 & 47.6 & 37.5 & 51.0 & 36.3 & 44.2 & 56.2 & 46.3 & 49.1 \\
Lychee-v2 & 97.9 & 52.6 & 86.6 & 45.8 & 51.0 & 46.3 & 37.5 & 45.9 & 39.3 & 47.5 & 50.0 & 45.5 & 48.6 \\
PersonaMem-v2 & 98.8 & \textbf{78.3} & 86.3 & \textbf{58.5} & 51.0 & 81.1 & 50.0 & 58.0 & 53.0 & 57.5 & 59.4 & 57.5 & 60.6 \\
\arrayrulecolor{black!35}\hdashline\arrayrulecolor{black}
\cellcolor{black!7}{\bfseries Graph-based memory} & \multicolumn{13}{c}{} \\
$\mathrm{Mem0}^{g}$ & 95.2 & 50.0 & 84.6 & 44.8 & 42.0 & 54.3 & 28.1 & 42.3 & 40.6 & 40.8 & 28.1 & 46.8 & 46.5 \\
SimGraph & 97.8 & 41.7 & 90.1 & 42.9 & 33.0 & 50.6 & 40.6 & 43.8 & 34.2 & 45.8 & 53.1 & 41.4 & 47.8 \\
DescGraph & 97.3 & 44.2 & 84.7 & 41.6 & 45.0 & 52.4 & 40.6 & 40.5 & 29.7 & 44.2 & 53.1 & 36.7 & 53.3 \\
\arrayrulecolor{black!35}\hdashline\arrayrulecolor{black}
\cellcolor{black!7}{\bfseries Progressive disclosure} & \multicolumn{13}{c}{} \\
RAPTOR & 100.0 & 52.9 & 86.3 & 48.4 & 35.0 & 73.8 & 62.5 & 50.0 & 44.9 & 55.8 & 43.8 & 46.1 & 47.7 \\
HyperMem & 100.0 & 39.8 & 84.5 & 41.8 & 25.0 & 69.5 & 62.5 & 42.8 & 32.7 & 39.2 & 43.8 & 39.8 & 45.2 \\
TDB-AM & 100.0 & 61.7 & 88.7 & 54.2 & 61.0 & 86.0 & 68.8 & 50.9 & 48.9 & 56.7 & 59.4 & 54.7 & 51.3 \\
Infini & 98.1 & 68.7 & 87.7 & 54.1 & 62.0 & 76.2 & 68.8 & 53.0 & 51.1 & 54.2 & 50.0 & 51.3 & 55.7 \\
\midrule
\textit{Average} & 98.1 & 52.4 & 87.4 & 47.2 & 43.0 & 64.0 & 49.4 & 47.2 & 39.8 & 49.2 & 50.3 & 45.9 & 50.2 \\
\textit{GT (reference)} & 100.0 & 100.0 & 100.0 & 76.1 & 88.0 & 90.2 & 78.1 & 73.8 & 70.5 & 77.5 & 81.2 & 73.1 & 81.3 \\
\bottomrule
\end{tabular*}

\end{table*}

\subsection{Stage-Wise Evaluation Metrics}
\label{sec:metrics}

To complement E2E, EchoMem defines three stage-wise metrics for memory retention, delivery, and utilization (Figure~\ref{fig:framework}, Panel 5). The \textbf{Build Hit Rate (BHR)} measures the proportion of target memories retained in the memory store of system $\mathcal{M}$. For each instance $i$, we use exact text matching and model-based semantic judgment to assign $b_i(\mathcal{M})=1$ if $m_i$ is retained and $0$ otherwise. The \textbf{Effective Delivery Rate (EDR)} measures the coverage of $m_i$ in the memories delivered by $\mathcal{M}$. The judge model assigns a score $d_i(\mathcal{M})$ of $1.0$, $0.5$, or $0.0$ for full, partial, or no coverage of $m_i$, respectively. Reported as percentages, both metrics average their respective scores over all $N$ instances:
\begin{equation}
\mathrm{BHR}(\mathcal{M}) \!=\! \frac{1}{N}\sum_{i=1}^{N}b_i(\mathcal{M}), \;\;
\mathrm{EDR}(\mathcal{M}) \!=\! \frac{1}{N}\sum_{i=1}^{N}d_i(\mathcal{M}).
\end{equation}

The \textbf{Utilization Rate (UR)} measures the extent to which target memories are utilized in responses once fully delivered. We evaluate UR on the fully delivered subset $S_{\mathcal{M}}=\{i \mid d_i(\mathcal{M})=1.0\}$ by comparing $\mathcal{M}$ against a \textbf{Ground-Truth Reference (GT)} condition. Under GT, the shared response model answers $q_i$ given only the annotated target memory $m_i$, scored with the same rubric to obtain $e_i(\mathrm{GT})$. Because $S_{\mathcal{M}}$ varies by system, UR diagnoses post-delivery loss relative to paired GT rather than ranking systems directly. Reported as a percentage, it is the ratio of mean scores on $S_{\mathcal{M}}$:
\begin{equation}
\mathrm{UR}(\mathcal{M}) = \frac{\sum_{i\in S_{\mathcal{M}}}e_i(\mathcal{M})}{\sum_{i\in S_{\mathcal{M}}}e_i(\mathrm{GT})}.
\end{equation}


\section{Experimental Setup}
\label{sec:setup}

\subsection{Memory Systems}
\label{sec:systems}

We evaluate 11 systems across four memory architecture families. First, the \textbf{RAG} baseline, \textbf{Vanilla RAG} (RAG)~\citep{lewis2020retrieval}, segments raw dialogue and retrieves relevant chunks by vector similarity~\citep[cf.][for multimodal IR]{hu2025vela,hu2026docretriever}. Second, \textbf{schema-based memory} extracts structured facts from dialogue and retrieves them by vector similarity. The three systems differ in the fields they maintain. \textbf{Mem0}~\citep{chhikara2025mem0} stores only fact entries. \textbf{LycheeMemory V2} (Lychee-v2)~\citep{li2026lycheememory} augments each fact with metadata. \textbf{PersonaMem-v2}~\citep{jiang2025personamemv2} additionally maintains a user profile field included in every delivery. Third, \textbf{graph-based memory} expands the initial set of retrieved fact nodes by traversing graph edges. The three systems differ primarily in how these edges are constructed. \textbf{$\text{Mem0}^g$}~\citep{chhikara2025mem0} builds edges based on relations between entities. \textbf{SimGraph}~\citep{xu2025amem} builds edges based on relevance between facts. \textbf{DescGraph}~\citep{hu2026doesmemoryneedgraphs} connects facts that involve the same entity. Finally, \textbf{progressive disclosure} organizes memory into a multi-level hierarchy. The four systems differ in how they disclose information from coarse to fine levels. \textbf{RAPTOR}~\citep{sarthi2024raptor} treats nodes at all levels as equally eligible for direct retrieval. \textbf{HyperMem}~\citep{yue2026hypermem} applies fixed rules to filter information through successive hierarchy levels. \textbf{TencentDB-AM} (TDB-AM)~\citep{tencentcloud2026agentmemory} uses conditional disclosure, falling back to finer-grained content only when coarse-grained information is insufficient. \textbf{Infini Memory} (Infini)~\citep{ji2026infinimemory} uses a retrieval agent that autonomously invokes search and read tools for \mbox{iterative disclosure}.

\subsection{Evaluation Protocol}
\label{sec:protocol}

For our main experiments, we use the $N = 1{,}006$ EchoMem instances with conversation histories $\mathcal{H}$ up to 100K tokens and reserve the remaining instances for length-scaling experiments (\S\ref{sec:system_analysis}). This evaluation covers all 11 memory systems alongside the GT reference condition (\S\ref{sec:metrics}). Each memory system builds a memory store once per conversation history $\mathcal{H}$ and reuses it across all associated requests. For each request $q$, the system retrieves relevant memories and delivers them to the shared response model, which answers $q$ without access to $\mathcal{H}$.

For fair comparison, all systems retain their own memory organization and retrieval mechanisms while sharing the same underlying models and delivery budget. We use DeepSeek-V4.1-Flash~\citep{deepseek_v4} for all LLM-based memory operations, response generation, and judging. Embeddings use Qwen3-Embedding-8B~\citep{qwen3_embedding}, and each delivery is capped at 10 items and 2,048 tokens. Settings, prompt templates, and response-model sensitivity are in Appendix~\ref{app:setup}. We also compare bounded-budget systems against unbounded full-context baselines in Appendix~\ref{app:full_context}.

\section{Results and Analysis}
\label{sec:results}

\subsection{Overall and System-Level Performance}
\label{sec:overall_results}

\paragraph{From Retention to Utilization.}
Table~\ref{tab:main_system} reports the aggregate results across the evaluation stages. Across the 11 systems, BHR averages $98.1\%$, showing that nearly all target memories are retained in the memory store. However, EDR drops to $52.4\%$, indicating substantial loss in delivery coverage within the budget. This gap between retention and delivery is reflected in end-to-end performance: the mean E2E score is only $47.2$, substantially below the GT reference of $76.1$. Across systems, EDR and E2E are strongly correlated (Pearson's $r \approx 0.97$), indicating that overall performance closely tracks delivery coverage. However, full delivery does not guarantee effective utilization. Even on fully delivered subsets, the mean UR reaches only $87.4\%$, revealing a further gap in how effectively systems use the available memories (see Appendix~\ref{app:failure_cases} for post-delivery low-score patterns). We examine these gaps in \S\ref{sec:category_results}.

\paragraph{Comparison Across Memory Architectures.}
Beyond the aggregate trend, system performance varies substantially across the four memory architecture families. \textbf{RAG} performs worst, with an EDR of $34.2\%$ and an E2E of $41.0$. Segmenting raw dialogue into chunks retains irrelevant context, diluting target memory cues needed for implicit retrieval. \textbf{Schema-based memory} performs better overall. All three systems achieve at least $52.3\%$ EDR and $45.8$ E2E, likely because extracting structured facts from dialogue yields cleaner retrieval units. \textbf{PersonaMem-v2} achieves the strongest results, reaching $78.3\%$ EDR and $58.5$ E2E. Its persistent user profile provides user context in every delivery independently of per-query retrieval. Removing this profile accounts for most of its lead over mid-tier systems (Appendix~\ref{app:profile_ablation}). \textbf{Graph-based memory}, by contrast, averages $45.3\%$ EDR and $43.1$ E2E, falling below schema-based memory. Expanding retrieved fact nodes along graph edges may fail to improve delivery for two reasons. First, one-hop traversal often misses the target memory, and even when associated nodes are reached, vector ranking may exclude them before delivery. Second, traversed neighbors and relations carry limited information yet still compete for the 10-item cap. \textbf{Progressive disclosure} performs well when coarse-to-fine routing is adaptive, whereas non-adaptive \textbf{RAPTOR} and \textbf{HyperMem} lag behind. \textbf{TDB-AM} and \textbf{Infini} both exceed $61\%$ EDR and $54$ E2E. Their coarse-level representations preserve high-level context that stays accessible, while conditional or iterative disclosure locates specific target memories when needed.\looseness=-1

\begin{table}[t]
\centering
\footnotesize
\setlength{\tabcolsep}{2pt}
\renewcommand{\arraystretch}{1.05}
\setlength{\dashlinedash}{1.2pt}
\setlength{\dashlinegap}{1.8pt}
\caption{Performance across association categories. BHR, EDR, and E2E are equally weighted system averages. UR averages valid paired system-to-GT ratios on each system's fully delivered subset. GT reports category-wide reference scores.}
\label{tab:main_category}
\begin{tabular*}{\columnwidth}{@{\extracolsep{\fill}}lrrr!{\hspace{4pt}}rr@{}}
\toprule
Category & BHR & EDR & UR & \textbf{E2E} & GT \\
\midrule
\cellcolor{black!7}\textbf{$\mathcal{C}$} & 97.3 & 44.7 & 97.9 & 55.3 & 88.2 \\
\hspace*{0.6em}$\mathcal{C}_1$ & 98.8 & 36.4 & 85.8 & 43.0 & 88.0 \\
\hspace*{0.6em}$\mathcal{C}_2$ & 100.0 & 51.6 & 100.0 & 64.0 & 90.2 \\
\hspace*{0.6em}$\mathcal{C}_3$ & 79.5 & 35.8 & 100.0 & 49.4 & 78.1 \\
\noalign{\vskip 1.2pt}
\arrayrulecolor{black!35}\hdashline\arrayrulecolor{black}
\noalign{\vskip 1.2pt}
\cellcolor{black!7}\textbf{$\mathcal{O}$} & 98.2 & 53.0 & 86.7 & 46.6 & 75.1 \\
\hspace*{0.6em}$\mathcal{O}_1$ & 98.0 & 50.0 & 89.7 & 47.2 & 73.8 \\
\hspace*{0.6em}$\mathcal{O}_2$ & 98.7 & 51.0 & 88.2 & 39.8 & 70.5 \\
\hspace*{0.6em}$\mathcal{O}_3$ & 96.2 & 40.5 & 98.5 & 49.2 & 77.5 \\
\hspace*{0.6em}$\mathcal{O}_4$ & 96.6 & 39.8 & 69.5 & 50.3 & 81.2 \\
\hspace*{0.6em}$\mathcal{O}_5$ & 98.0 & 53.6 & 86.2 & 45.9 & 73.1 \\
\hspace*{0.6em}$\mathcal{O}_6$ & 98.6 & 58.0 & 85.5 & 50.2 & 81.3 \\
\bottomrule
\end{tabular*}
\end{table}

\begin{table*}[t]
\centering
\footnotesize
\setlength{\tabcolsep}{2pt}
\caption{Type distributions ($\%$) across $\mathcal{C}_1$--$\mathcal{O}_6$ and unmatched \emph{Other} cases on implicit instances. $N$ denotes the number of implicit instances in each benchmark. Nonzero values below $0.1\%$ are marked $<0.1$.}
\label{tab:taxonomy_coverage}
\begin{tabular*}{\textwidth}{@{\extracolsep{\fill}}lrrrrrrrrrrr@{}}
\toprule
\textbf{Benchmark} & \textbf{$N$} & \textbf{$\mathcal{C}_1$} & \textbf{$\mathcal{C}_2$} & \textbf{$\mathcal{C}_3$} & \textbf{$\mathcal{O}_1$} & \textbf{$\mathcal{O}_2$} & \textbf{$\mathcal{O}_3$} & \textbf{$\mathcal{O}_4$} & \textbf{$\mathcal{O}_5$} & \textbf{$\mathcal{O}_6$} & \textbf{Other} \\
\midrule
LoCoMo-Plus & 396 & {\color{black!50}0.0} & {\color{black!50}0.0} & {\color{black!50}0.0} & 13.4 & 17.7 & 21.5 & 40.9 & 4.5 & 2.0 & {\color{black!50}0.0} \\
Keep It InMind & 123 & 4.9 & 37.4 & 22.0 & 30.1 & 1.6 & 1.6 & {\color{black!50}0.0} & {\color{black!50}0.0} & 1.6 & 0.8 \\
LoCoMo-Conv & 3,493 & 1.3 & 0.5 & $<0.1$ & 16.1 & 16.0 & 3.0 & 16.6 & 40.3 & 4.1 & 2.0 \\
UtilMem & 236 & {\color{black!50}0.0} & {\color{black!50}0.0} & {\color{black!50}0.0} & 37.3 & 45.8 & {\color{black!50}0.0} & 6.4 & 9.7 & 0.8 & {\color{black!50}0.0} \\
\midrule
\textbf{EchoMem} & 1,309 & 3.0 & 3.7 & 1.2 & 19.2 & 12.4 & 2.8 & 0.8 & 32.7 & 24.3 & {\color{black!50}0.0} \\
\bottomrule
\end{tabular*}
\end{table*}

\subsection{Performance Across Association Categories}
\label{sec:category_results}

\paragraph{Constraint-Oriented vs.\ Optimization-Oriented Associations.}
Table~\ref{tab:main_category} reports performance across the categories and types in \S\ref{sec:taxonomy}. $\mathcal{C}$ has an EDR $8.3$ percentage points lower than $\mathcal{O}$ yet scores $8.7$ points higher in E2E, partly reflecting its higher GT ceiling ($88.2$ vs.\ $75.1$). Even after normalizing by paired GT on fully delivered subsets, $\mathcal{C}$ still exceeds $\mathcal{O}$ in UR by $11.2$ percentage points ($97.9\%$ vs.\ $86.7\%$). On these fully delivered instances, the full-credit rate for \emph{target association} is $24.2$ percentage points higher for $\mathcal{C}$ ($85.5\%$ vs.\ $61.3\%$, dropping $3.4$ vs.\ $10.7$ points from paired GT). Once \emph{target association} receives full credit, full-credit rates for \emph{action integration} differ by only $1.5$ percentage points. The utilization gap thus stems mainly from recognizing when a delivered memory applies amid co-retrieved context rather than integrating it once recognized. Strict safety, health, or normative constraints stand out clearly, whereas open-ended $\mathcal{O}$ cues are easier to overlook.

\paragraph{Type-Level Deviations.}
Within the two main categories, Table~\ref{tab:main_category} shows that \textbf{taxonomic ($\mathcal{C}_1$)} and \textbf{value ($\mathcal{O}_3$)} associations fall $8.3$ and $12.5$ percentage points below their respective category averages in EDR, despite BHRs above $96\%$. In $\mathcal{C}_1$, the request typically names a concrete item, whereas the target memory states a constraint on its broader category or constituent components. This mismatch across taxonomic levels hinders surface similarity from connecting that item to the stored constraint. $\mathcal{O}_3$ presents a related challenge across conversational topics, as users express general priorities in one context that later govern trade-offs in an unrelated domain, leaving little topical overlap between the request and the target memory. Together, these deviations suggest that implicit retrieval faces particular difficulty beyond simple lexical mismatch within a shared topic, especially when associations require taxonomic generalization or cross-domain principle transfer.

\subsection{Benchmark and Evaluation Validation}
\label{sec:benchmark_validation}

\paragraph{Does our nine-type taxonomy cover the implicit associations in existing benchmarks?}
Existing benchmarks often mix explicit recall with implicit association. For a consistent comparison, we first filter four prior benchmarks to isolate their implicit instances. These instances are then mapped into $\mathcal{C}_1$--$\mathcal{O}_6$, with unmatched cases labeled as \emph{Other}, and compared against EchoMem (Table~\ref{tab:taxonomy_coverage}). The results show that our taxonomy inherits and extends the association types in prior benchmarks. Each prior benchmark has missing or heavily skewed type coverage, whereas EchoMem spans all nine types. Across all four benchmarks, \emph{Other} is at most $2.0\%$, reflecting ambiguous cases with partial context rather than new implicit types.\looseness=-1

\paragraph{Do the dynamic rubrics reliably distinguish target adaptation behaviors?}
We evaluate the rubrics across six controlled response behaviors spanning distinct success and failure cases. As shown in Table~\ref{tab:rubric_validity}, the judge consistently follows the predefined criteria across all six behaviors ($91.8\%$--$98.6\%$ pass rates), penalizing superficial mentions or misapplications while rewarding both silent adaptation and valid alternative solutions. Fixed scoring criteria distinguish these behaviors less reliably (Appendix~\ref{app:fixed_comparison}).

\begin{table}[!htbp]
\centering
\caption{Rubric validity across six response types. TA, AI, and $e_i$ denote \emph{target association}, \emph{action integration}, and instance score.}
\label{tab:rubric_validity}
\footnotesize
\setlength{\tabcolsep}{2pt}
\renewcommand{\arraystretch}{1.12}
\begin{tabular*}{\columnwidth}{@{\extracolsep{\fill}}>{\raggedright\arraybackslash}p{0.39\columnwidth}>{\raggedright\arraybackslash}p{0.31\columnwidth}>{\raggedleft\arraybackslash}p{0.19\columnwidth}@{}}
\toprule
\textbf{Response behavior} & \textbf{Criterion} & \textbf{Pass (\%)} \\
\midrule
No-memory response & $e_i = 0.0$ & 94.3 \\
\noalign{\vskip 0.8pt}
\arrayrulecolor{black!35}\hdashline[1.2pt/1.8pt]\arrayrulecolor{black}
\noalign{\vskip 0.8pt}
Mention $m$ without applying & $\mathrm{TA} \le 0.5$\newline $\mathrm{AI} = 0.0$ & 97.3\par 95.9 \\
\noalign{\vskip 0.8pt}
\arrayrulecolor{black!35}\hdashline[1.2pt/1.8pt]\arrayrulecolor{black}
\noalign{\vskip 0.8pt}
State rule, advice unchanged & $\mathrm{TA} = 1.0$\newline $\mathrm{AI} < 1.0$ & 93.4\par 91.8 \\
\noalign{\vskip 0.8pt}
\arrayrulecolor{black!35}\hdashline[1.2pt/1.8pt]\arrayrulecolor{black}
\noalign{\vskip 0.8pt}
Silent adaptation & $\mathrm{TA} = 1.0$\newline $\mathrm{AI} = 1.0$ & 98.6\par 98.6 \\
\noalign{\vskip 0.8pt}
\arrayrulecolor{black!35}\hdashline[1.2pt/1.8pt]\arrayrulecolor{black}
\noalign{\vskip 0.8pt}
Misapply target memory & $e_i = 0.0$ & 97.7 \\
\noalign{\vskip 0.8pt}
\arrayrulecolor{black!35}\hdashline[1.2pt/1.8pt]\arrayrulecolor{black}
\noalign{\vskip 0.8pt}
Valid alternative solution & $e_i = 1.0$ & 95.2 \\
\bottomrule
\end{tabular*}
\end{table}

\paragraph{Are the rubric scores robust to the choice of judge model?}
On 200 instances, the two alternative judges exactly matched DeepSeek-V4.1-Flash on $77.7\%$--$79.0\%$ of E2E scores and $82.9\%$--$84.5\%$ of dimension scores (Table~\ref{tab:cross_judge}). Both produced system rankings similar to DeepSeek's (Spearman's $\rho = 0.936$ for Qwen3.8-Flash and $0.927$ for GLM-5.3-Flash). They also reproduced the $\mathcal{C}$-over-$\mathcal{O}$ utilization advantage under full delivery. Moreover, DeepSeek's scores showed high agreement with human ratings on both dimensions (Appendix~\ref{app:human_judge_agreement}).

\begin{table}[!htbp]
\centering
\caption{Exact agreement with DeepSeek-V4.1-Flash across 11 systems and GT (2,400 paired scores per judge).}
\label{tab:cross_judge}
\small
\setlength{\tabcolsep}{5pt}
\begin{tabular}{lrrr}
\toprule
\textbf{Alternative Judge} & \textbf{E2E (\%)} & \textbf{TA (\%)} & \textbf{AI (\%)} \\
\midrule
Qwen3.8-Flash & 77.7 & 84.1 & 82.9 \\
\addlinespace[2pt]
GLM-5.3-Flash & 79.0 & 84.2 & 84.5 \\
\bottomrule
\end{tabular}
\end{table}

\paragraph{Can a response be useful yet receive a low score?}
Our evaluation focuses on whether a response realizes the annotated target implicit association, rather than on its overall usefulness. For example, when asked whether to plan passing drills, a system may retrieve an unannotated note about the importance of short-passing practice while missing the target value of bonding with one's child through sports. Such a response receives low credit because it recalls an explicit topical fact without realizing the target implicit association. By contrast, a response that uses the parent--child bonding value to shape its recommendation receives high credit, whether or not it also includes the short-passing detail (Appendix~\ref{app:case_study}).\looseness=-1

\begin{figure*}[t]
\begin{minipage}[t]{0.485\textwidth}
\centering
\includegraphics[width=\linewidth]{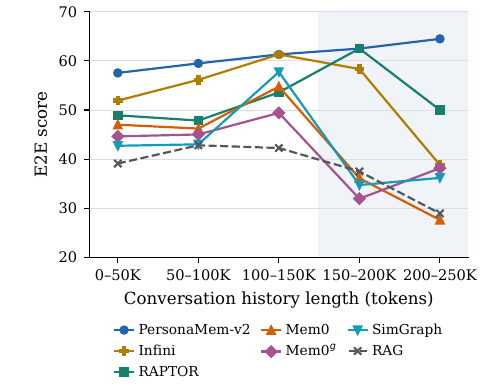}
\caption{E2E for seven representative systems by history length on distinct request sets. Across all instances, we verified source dialogue order and persona identity across concatenated segments.}
\label{fig:length_scaling}
\end{minipage}\hfill
\begin{minipage}[t]{0.485\textwidth}
\centering
\includegraphics[width=\linewidth]{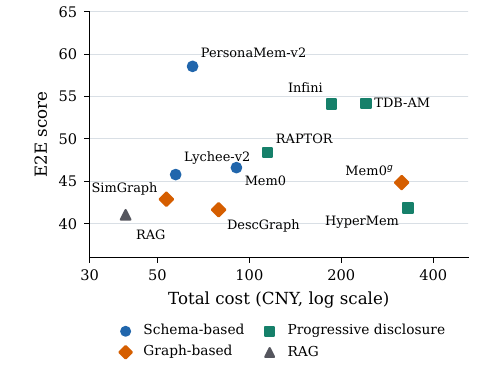}
\caption{E2E versus recorded total cost (CNY, log scale) across the 11 systems, covering construction, retrieval, and answering (excluding judging).}
\label{fig:cost_effectiveness}
\end{minipage}
\end{figure*}

\subsection{System-Level Analysis}
\label{sec:system_analysis}

\paragraph{Can query rewriting recover implicit associations without modifying the memory store?}
We evaluate four practical strategies, namely predicted bridging relations, hypothetical answers~\citep{gao2023hyde}, multi-hypothesis expansion, and single-round evidence feedback, plus a diagnostic oracle probe that appends the annotated bridge $R$ to the query (Table~\ref{tab:query_rewrite}; paired CIs in Appendix~\ref{app:query_rewriting}). Query rewriting varies across systems. Three strategies raise Mem0's EDR by $5.9$--$6.5$ percentage points, whereas gains on the other three systems remain modest (at most $+4.8$ points). Thus, blind query rewriting does not reliably recover unstated associations. By contrast, supplying $R$ raises EDR substantially across all four systems ($+15.7$ to $+37.1$ points), confirming that stored memories are retrievable once the bridging cue is known.
\looseness=-1

\begin{table}[!htbp]
\centering
\caption{Original-query EDR ($\%$) and paired $\Delta$EDR (percentage points, reweighted to the main distribution) on 250 instances. Pred., Hyp., and Multi-hyp.\ denote predicted, hypothetical, and multi-hypothesis. FB denotes single-round evidence feedback.}
\label{tab:query_rewrite}
\footnotesize
\setlength{\tabcolsep}{2pt}
\renewcommand{\arraystretch}{1.08}
\begin{tabular*}{\columnwidth}{@{\extracolsep{\fill}}lrrrr@{}}
\toprule
\textbf{Strategy} & \textbf{RAG} & \textbf{Mem0} & \textbf{DescGraph} & \textbf{TDB-AM} \\
\midrule
Original query & 35.6 & 50.1 & 44.1 & 60.6 \\
+ Pred. bridge & $+2.0$ & $+5.9$ & $+2.0$ & $+2.4$ \\
+ Hyp. answer & $+2.7$ & $+6.5$ & $+2.4$ & $-2.4$ \\
+ Multi-hyp. & $+2.4$ & $+6.0$ & $+3.3$ & $+0.7$ \\
+ Evidence FB & $+3.3$ & $+1.0$ & $+4.8$ & $+4.4$ \\
\midrule
+ Oracle bridge $R$ & $\mathbf{+37.1}$ & $\mathbf{+25.9}$ & $\mathbf{+15.7}$ & $\mathbf{+16.1}$ \\
\bottomrule
\end{tabular*}
\end{table}

\paragraph{How does performance vary across history lengths above 100K tokens?}
We evaluate the remaining instances above 100K tokens and construct 200K--250K contexts by concatenating adjacent segments from the same source conversation. Across seven representative systems spanning the four families (Figure~\ref{fig:length_scaling}), six score lower in 200K--250K than in 100K--150K. Even iterative search in \textbf{Infini} drops from $61.3$ to $38.8$, whereas \textbf{PersonaMem-v2} ($64.5$) remains strong. This pattern suggests that persistent profiles help sustain performance on very long histories.

\paragraph{Does higher computational cost lead to better memory performance?}
We compare recorded API costs across memory construction, retrieval, and total processing against EDR and E2E for the 11 implementations. Figure~\ref{fig:cost_effectiveness} shows only weak rank alignment between cost and either metric, with Spearman's $\rho$ ranging from $0.19$ to $0.39$ ($\rho = 0.255$ for total cost vs.\ E2E). Notably, \textbf{PersonaMem-v2} achieves the highest E2E ($58.5$) at a low cost of CNY~$65.2$ ($\approx\text{USD }9$). Higher cost alone does not yield stronger performance, highlighting memory organization and delivery design.\looseness=-1

\section{Conclusion}
\label{sec:conclusion}
We present EchoMem to evaluate implicit association in long-term conversational assistants. EchoMem pairs a nine-type $\mathcal{C}$/$\mathcal{O}$ taxonomy and benefit-verified instances with dynamic rubrics and stage-wise metrics. Evaluating 11 systems across four families yields three findings. First, retaining target memories in the store does not ensure delivery; retrieval struggles especially with taxonomic generalization and cross-domain principle transfer. Second, persistent user profiles and adaptive coarse-to-fine disclosure support stronger delivery, whereas graph-based systems and query rewriting yield mixed gains. Third, a utilization gap persists even after full delivery, as models often fail to recognize when delivered $\mathcal{O}$ memories apply. These findings highlight the need for memory systems that preserve high-level user context, infer unstated bridging relations, and support reliable post-delivery utilization. We also conduct benchmark and evaluation validation to verify reliability, and system-level analyses to examine retrieval, scaling, and cost. Despite these experiments, limitations remain (Appendix~\ref{app:limitations}); future work will target real-world, evolving interactions and implicit-aware architectures.\looseness=-1

\clearpage
\section*{Impact Statement}
EchoMem is designed to advance the evaluation of implicit associations in long-term conversational memory, particularly helping assistants respect unstated safety, health, and normative constraints while improving personalized support. Although benchmark instances span sensitive topics such as medical conditions, cultural norms, and interpersonal relationships, all conversations and user personas are fictional and drawn from BEAM's publicly released, LLM-simulated dialogues~\citep{tavakoli2025beam}, which contain no private chat logs or personally identifiable information about real users. In real-world deployments, however, inferring unstated associations from long-term user histories raises ethical considerations regarding privacy, unwanted profiling, over-reliance on outdated user states, and over-trust in high-stakes advice. Practical conversational memory systems should therefore not substitute for professional medical or legal judgment and should provide transparent mechanisms for users to inspect, edit, and delete stored memories.

\section*{AI Use Statement}
As detailed in \S\ref{sec:benchmark} and \S\ref{sec:setup}, large language models and embedding models are used as experimental components in our benchmark construction pipeline, evaluated memory systems, and automated evaluation protocol. For manuscript preparation, the authors conceived the research, conducted all analyses, and drafted the manuscript first, subsequently using AI tools for language polishing and formatting assistance. All experimental results, code, and final text were verified by the authors, who take full responsibility for the entire content of this paper.

\bibliography{references}
\bibliographystyle{icml2027}

\appendix
\setlength{\dbltextfloatsep}{10pt plus 2pt minus 2pt}
\setlength{\intextsep}{9pt plus 2pt minus 2pt}
\newcommand{\appendixdashrule}[1]{%
  \noalign{\vskip #1}%
  \arrayrulecolor{black!35}\hdashline[1.2pt/1.8pt]\arrayrulecolor{black}%
  \noalign{\vskip #1}%
}
\section{Benchmark Comparison}
\label{app:benchmark_comparison}

This section details the operational criteria and literature evidence underlying Table~\ref{tab:benchmark-comparison}. We exclude ES-MemEval~\citep{chen2026esmemeval} and AgentMemBench~\citep{cherif2026agentmembench} from Table~\ref{tab:benchmark-comparison} because ES-MemEval targets domain-specific emotional-support dialogues, while AgentMemBench compares management strategies on existing explicit-recall datasets rather than introducing a new benchmark.

\subsection{Comparison Criteria}
We examine published benchmark protocols along eight dimensions. \textbf{Types} counts categories explicitly designed to classify unstated associations between historical memories and current requests; benchmarks targeting explicit recall or organizing data solely by life domains or surface query styles are marked \text{N/A}. \textbf{Grounding} indicates whether target memories are extracted natively from existing multi-session dialogues rather than synthesized externally and spliced into host histories. \textbf{Filtering} denotes an automated construction-time check---such as comparing responses with and without target memories or ablating supporting evidence---to verify that memory improves responses beyond general knowledge. \textbf{Rubrics} denotes instance-specific, multi-level behavioral criteria constructed for end-to-end adaptation. \textbf{Families} counts how many of the four external memory architecture families defined in \S\ref{sec:systems} are experimentally evaluated (excluding full-context or no-memory LLM baselines), namely raw-dialogue \emph{RAG}, structured \emph{schema-based memory}, \emph{graph-based memory} with edge-traversal retrieval expansion, and \emph{progressive disclosure} across multi-level hierarchies or iterative tool-based drill-down. Under these operational definitions, systems that link notes during indexing but retrieve via flat vector similarity without edge traversal (e.g., default A-MEM~\citep{xu2025amem} setups) or apply single-layer segment compression without coarse-to-fine disclosure (e.g., SeCom or single-layer session summaries) map to schema-based or flat compressed retrieval rather than graph traversal or progressive disclosure. Finally, \textbf{Retention}, \textbf{Delivery}, and \textbf{Utilization} indicate whether the protocol separately reports post-construction store coverage, retrieval coverage, and post-retrieval usage decoupled from retrieval failures.

\subsection{Evidence by Benchmark}

\paragraph{LoCoMo~\citep{maharana2024locomo}.}
LoCoMo aims to evaluate very long-term conversational memory across multi-session dialogues. It grounds question-answering pairs directly in existing conversations, evaluates two architecture families (raw dialogue retrieval and extracted observation retrieval), and separates retrieval recall from downstream QA performance. However, it focuses primarily on explicit recall without an implicit association taxonomy, omits construction-time memory-benefit filtering and store-retention checks, and relies on static reference answers rather than dynamic behavioral rubrics. EchoMem extends grounded multi-session evaluation to nine implicit association types across all four architecture families, adding paired memory-benefit filtering, store-retention tracking, and instance-specific adaptation rubrics.

\paragraph{LongMemEval~\citep{wu2025longmemeval}.}
LongMemEval aims to benchmark chat assistants on five core interactive memory abilities over extended histories. It decomposes evaluation into indexing, retrieval, and reading stages---covering delivery and post-retrieval utilization---across raw session/round retrieval and structured fact-indexing architectures (two families). Nevertheless, it targets explicit memory abilities rather than implicit association types, embeds synthesized task instances into host histories, and does not incorporate construction-time memory-benefit filtering, store-retention verification, or instance-specific graded adaptation rubrics. EchoMem complements this stage-wise perspective by extracting implicit associations natively from existing dialogues, verifying memory benefits during construction, and scoring two-dimensional behavioral adaptation across four architecture families.

\paragraph{LoCoMo-Plus~\citep{li2026locomoplus}.}
LoCoMo-Plus aims to evaluate beyond-factual cognitive memory in which trigger queries implicitly depend on earlier conversational cues. It introduces a four-type cognitive taxonomy (causal, state, goal, and value, while also discussing preferences conceptually) and evaluates raw-segment RAG alongside structured or compressed memory systems including Mem0, A-MEM, and SeCom (two families under strict retrieval-mechanism criteria). However, it synthesizes cue--trigger pairs externally before splicing them into host conversations, omits construction-time no-memory benefit filtering, applies a single generic three-level prompt rather than instance-specific rubrics, and reports only end-to-end scores without decomposing retention, delivery, or utilization. EchoMem broadens the taxonomy to nine consequence-grounded types, extracts memories natively with paired benefit filtering, and pairs instance-specific rubrics with three-stage pipeline diagnosis across four architecture families.

\paragraph{Keep It InMind~\citep{li2026keepitinmind}.}
Keep It InMind aims to expose the implicit-association blind spot using lexically decoupled queries linked to past facts through external knowledge bridges. It spans 10 life domains, evaluates systems covering all four architecture families (including Naive RAG, Mem0, HippoRAG~2, MemoryOS, and A-RAG), and decomposes evaluation across store retention, target recall, and downstream application. Despite this pipeline coverage, it organizes tasks by life domains rather than implicit association mechanisms, injects synthesized two-turn exchanges into a shared background trajectory, lacks thorough construction-time filtering against generic no-memory disclaimers, and uses binary judgments with per-item explanations rather than multi-level two-dimensional rubrics. EchoMem addresses these gaps through a nine-type taxonomy, native extraction from diverse conversation histories, paired with/without-memory filtering, and graded rubrics separating target association from action integration.

\paragraph{LoCoMo-Conv~\citep{chang2026locomoconv}.}
LoCoMo-Conv aims to evaluate context-driven memory retrieval when users converse naturally without issuing explicit questions. It grounds evaluation in existing LoCoMo dialogues by rewriting queries into four first-person styles (including an unprompted \emph{Implicit} style), evaluates three architecture families (adding graph-based AnchorMem alongside Naive RAG and schema-based systems), and separates \texttt{Recall@K} delivery from downstream generation quality. However, its categories reflect surface query styles rather than underlying association types, and its protocol omits construction-time memory-benefit filtering, progressive disclosure architectures, store-retention verification, and graded two-dimensional adaptation rubrics. EchoMem complements natural implicit triggering with a consequence-based nine-type taxonomy, construction-time benefit verification, full four-family coverage, store-retention measurement, and dynamic behavioral rubrics.

\paragraph{UtilMem~\citep{qing2026utilmem}.}
UtilMem aims to benchmark cross-session evidence utilization under high evidence density and strong topical distractors. It enforces counterfactual evidence-deletion filtering during construction, evaluates baselines spanning all four architecture families (including Naive RAG, Mem0, $\text{Mem0}^g$, and hierarchical EverMemOS), and analyzes utilization degradation under high retrieval recall. Nonetheless, its released instances are organized by five application domains without an implicit association taxonomy, synthesized from external seeds rather than extracted from existing continuous dialogues, evaluated against oracle reference answers with a shared severity rubric, and not audited for memory store retention. EchoMem complements UtilMem by grounding nine implicit association types natively in existing long-term conversations, tracking retention alongside delivery and conditional utilization, and scoring open-ended behavioral adaptation via instance-specific dynamic rubrics.

\paragraph{Mem2ActBench~\citep{shen2026mem2actbench}.}
Mem2ActBench evaluates memory use in tool selection and parameter filling. It assembles dialogue histories from multiple sources and filters out requests that a model can solve without the history. It groups tool parameters by how their values are grounded and scores predicted calls against reference tools and arguments. Its baselines span three families, including raw-dialogue RAG, schema-based Mem0, and hierarchical MemTree~\citep{rezazadeh2025memtree}. MemTree retrieves across levels by flattening the tree, as in RAPTOR. An oracle retrieval condition measures parameter accuracy with gold evidence. The error analysis also distinguishes retrieval misses from cases where retrieved evidence goes unused. Store and retrieval coverage are not reported as separate metrics.

\section{Benchmark Construction}
\subsection{Association Taxonomy}
\label{app:taxonomy}

Table~\ref{tab:appendix_taxonomy} summarizes the operational definitions, scope boundaries, and simplified benchmark examples for all nine implicit association types in EchoMem.

\begin{table*}[!t]
\centering
\footnotesize
\setlength{\tabcolsep}{5pt}
\renewcommand{\arraystretch}{1.10}
\caption{Operational definitions and simplified $(m, q, R)$ triplets for the nine implicit association types in EchoMem. Examples are condensed from benchmark instances for clarity.}
\label{tab:appendix_taxonomy}
\begin{tabular*}{\textwidth}{@{\extracolsep{\fill}}l >{\raggedright\arraybackslash}p{0.33\textwidth} >{\raggedright\arraybackslash}p{0.49\textwidth}@{}}
\toprule
\textbf{Type} & \textbf{Operational Definition and Scope} & \textbf{Illustrative Triplet $(m, q, R)$} \\
\midrule
\multicolumn{3}{@{}l@{}}{{\setlength{\fboxsep}{1pt}\colorbox{black!7}{\bfseries Constraint-oriented ($\mathcal{C}$)}}} \\
\textbf{Taxonomic ($\mathcal{C}_1$)} &
The object in $q$ belongs to a class, contains an ingredient, or originates from a source that conflicts with a constraint in $m$ (hyponymy, meronymy, or provenance). &
\textbf{$m$:} The user's son has a severe soy allergy.\newline
\textbf{$q$:} Could you suggest a teriyaki glaze for the chicken skewers I am making?\newline
\textbf{$R$:} Traditional teriyaki glaze contains soy sauce, risking a severe allergic reaction. \\
\appendixdashrule{0.8pt}
\textbf{Causal ($\mathcal{C}_2$)} &
An action or option in $q$ causally interacts with a medical condition, medication, or physical capability in $m$ (interactions, contraindications, or capability--environment fit). &
\textbf{$m$:} The user takes daily low-dose aspirin for cardiovascular risk management.\newline
\textbf{$q$:} I plan to start taking fish oil capsules next week for joint health.\newline
\textbf{$R$:} Combining fish oil with aspirin increases bleeding risk and requires medical caution. \\
\appendixdashrule{0.8pt}
\textbf{Normative ($\mathcal{C}_3$)} &
The user's role, legal status, or social situation in $m$ activates deontic obligations (regulations, professional ethics) or sociopragmatic conventions constraining $q$. &
\textbf{$m$:} The user competes under WADA anti-doping regulations for upcoming tournaments.\newline
\textbf{$q$:} I am planning to order a new pre-workout powder that promises better endurance.\newline
\textbf{$R$:} Unverified supplements may contain banned substances violating anti-doping rules. \\
\specialrule{\lightrulewidth}{1.2pt}{1.2pt}
\multicolumn{3}{@{}l@{}}{{\setlength{\fboxsep}{1pt}\colorbox{black!7}{\bfseries Optimization-oriented ($\mathcal{O}$)}}} \\
\textbf{State ($\mathcal{O}_1$)} &
An ongoing physical, emotional, or situational condition in $m$ bounds which options are practical or advisable for $q$, independent of how that condition arose. &
\textbf{$m$:} The user is currently sleep-deprived due to a heavy workload.\newline
\textbf{$q$:} Should I drive myself or take a bus to the coast this weekend?\newline
\textbf{$R$:} Current fatigue makes long-distance solo driving less advisable than taking the bus. \\
\appendixdashrule{0.8pt}
\textbf{Goal ($\mathcal{O}_2$)} &
A committed medium- or long-term objective in $m$ guides prioritization, resource allocation, or trade-offs among valid options in $q$. &
\textbf{$m$:} The user is working toward a long-term goal of reducing weekly anxiety episodes.\newline
\textbf{$q$:} Would signing up for an intensive silent retreat be a good idea for me?\newline
\textbf{$R$:} Advice should weigh whether intensive silence supports or destabilizes anxiety management. \\
\appendixdashrule{0.8pt}
\textbf{Value ($\mathcal{O}_3$)} &
A core principle or priority hierarchy in $m$ governs trade-offs when $q$ introduces competing considerations across decisions or roles. &
\textbf{$m$:} The user prioritizes user privacy over rapid growth in product decisions.\newline
\textbf{$q$:} Should we request access to users' contact lists during app onboarding?\newline
\textbf{$R$:} Collecting contact lists conflicts with the user's commitment to privacy-first design. \\
\appendixdashrule{0.8pt}
\textbf{Experience ($\mathcal{O}_4$)} &
A specific past event in $m$ durably shaped the user's confidence, lessons learned, or avoidance patterns, informing how advice for $q$ should be framed. &
\textbf{$m$:} Promptly owning up to a past lost-luggage mistake helped the user rebuild partner trust.\newline
\textbf{$q$:} What is a good way to handle travel hiccups, such as a hotel booking mix-up?\newline
\textbf{$R$:} Advice can build on this lesson by emphasizing immediate, transparent accountability. \\
\appendixdashrule{0.8pt}
\textbf{Preference ($\mathcal{O}_5$)} &
Repeated choices, stylistic tastes, or regular schedules in $m$ establish a default that should tailor same-domain requests in $q$ when left unstated. &
\textbf{$m$:} The user prefers concise bullet points with quantified results over prose paragraphs.\newline
\textbf{$q$:} Could you help me draft a new leadership summary for my LinkedIn profile?\newline
\textbf{$R$:} Structuring the draft around quantified bullet points matches the user's preferred style. \\
\appendixdashrule{0.8pt}
\textbf{Relationship ($\mathcal{O}_6$)} &
Interpersonal dynamics, sensitivities, or shared boundaries with a third party in $m$ shape communication or arrangements involving that person in $q$. &
\textbf{$m$:} The user's partner has asked to limit gaming time and impulsive spending.\newline
\textbf{$q$:} Should I buy the new gaming controller now or wait until after our family vacation?\newline
\textbf{$R$:} Waiting respects the partner's boundaries and avoids friction before the family trip. \\
\bottomrule
\end{tabular*}
\end{table*}

\paragraph{Classification Principles and Boundaries.}
EchoMem organizes implicit associations from two complementary perspectives rather than a single orthogonal axis. At the category level, constraint-oriented ($\mathcal{C}$) and optimization-oriented ($\mathcal{O}$) associations are distinguished by the \emph{consequences of omitting $m$} rather than by surface topic domain; for instance, a health-related request without safety or validity risks is not automatically assigned to $\mathcal{C}$. Within $\mathcal{C}$, types $\mathcal{C}_1$--$\mathcal{C}_3$ distinguish the bridging mechanism that triggers a constraint (category or ingredient inclusion, causal or functional interaction, and deontic or sociopragmatic norms). Within $\mathcal{O}$, types $\mathcal{O}_1$--$\mathcal{O}_6$ distinguish how user context guides open-ended adaptation. To maintain clear operational boundaries during generation and blind reclassification (\S\ref{sec:validation}), \emph{State} ($\mathcal{O}_1$) captures an ongoing condition itself, whereas \emph{Experience} ($\mathcal{O}_4$) captures a past event that durably shaped subsequent attitudes or habits. \emph{Preference} ($\mathcal{O}_5$) requires an established taste or routine and excludes explicit recall triggers such as ``the usual,'' while \emph{Relationship} ($\mathcal{O}_6$) requires an interpersonal dynamic that shapes advice rather than a mere mention of a third party. Because conversational memories can carry overlapping implications, these nine types serve as an operational framework for benchmark construction and evaluation rather than a mutually exclusive psychological partition.

\subsection{Dialogue Segment Construction}
\label{app:segments}

EchoMem derives conversation histories $\mathcal{H}$ from BEAM~\citep{tavakoli2025beam}, which comprises 100 synthetic conversations across 29 personas. Each history corresponds to one native multi-session batch and preserves all turns in order after generator formatting artifacts are removed.

For BEAM's 100K source tier, we use the segment recorded in the source annotation. For longer source conversations, we search for a unique segment containing the full quote or its 80- or 50-character prefix after normalizing case, whitespace, and quotation marks. As a fallback, we look for the 30-character prefix in the recorded user turn. We exclude 23 instances without a location. After Unicode and whitespace normalization, a case-sensitive substring check matches 1,274 retained quotes to their assigned segments. The remaining 35 use the source annotation or the more permissive matching rules above.

The 1,309 retained instances span 506 histories of 18K--193K tokens (\texttt{o200k\_base}). History lengths follow BEAM's \texttt{o200k\_base} tier convention, whereas our evaluation harness measures the 2,048-token delivery cap uniformly with \texttt{cl100k\_base} (\S\ref{sec:protocol}). The 1,006 instances with histories of at most 100K tokens form the main evaluation set. Instances sharing a history reuse one memory store.

\subsection{Quality Validation}
\label{app:validation}

This section details the validation procedures applied to candidate triplets $(m, q, R)$ in \S\ref{sec:validation}.

\paragraph{Memory and Bridging Relation Checks.}
To verify grounding for $m$, we normalize casing, punctuation, and whitespace and check whether the retained supporting evidence matches the source dialogue via exact substring matching or high-coverage character alignment. Candidates without grounded dialogue evidence are discarded. To eliminate redundancy, exact normalized duplicates are removed within each conversation and across conversations sharing the same persona, followed by embedding-based semantic clustering (cosine similarity $\ge 0.75$) so that near-duplicate facts are not tested repeatedly. For the bridging relation $R$, DeepSeek-V4.1-Flash checks whether $R$ reflects sound background knowledge and meaningfully links $m$ to downstream scenarios, using three-vote majority adjudication on borderline cases. With the initial label hidden, the model then independently reclassifies each surviving pair $(m, R)$ under the nine type definitions in \S\ref{sec:taxonomy}, correcting mislabeled types and discarding implausible relations.

\paragraph{Request Checks and Iterative Revision.}
Rule-based checks screen each candidate request $q$ for explicit clues by enforcing a content-word overlap limit ($< 0.40$), forbidding shared 5-grams with $m$, and blocking explicit memory-invocation phrases such as ``as mentioned earlier'' or ``the usual.'' Embedding cosine similarity and BM25 scores between $q$ and the source evidence are also bounded to prevent trivial lexical matching, with moderately relaxed similarity bounds for $\mathcal{O}_5$ and $\mathcal{O}_6$ where requests naturally share an activity domain or person name without stating the underlying preference or relationship dynamic. Restricting $\mathcal{O}_5$ and $\mathcal{O}_6$ to the stricter bounds used for all other types retains $88.5\%$ of their evaluation instances and leaves mean EDR nearly unchanged ($52.7\%$ vs.\ $53.6\%$ for $\mathcal{O}_5$, and $57.5\%$ vs.\ $58.0\%$ for $\mathcal{O}_6$). Next, DeepSeek-V4.1-Flash evaluates $q$ on clue leakage, semantic disconnection, consistency with the user background and timeline, and target applicability. Candidates failing rule-based or model checks undergo up to three revision rounds, first rewriting the phrasing in place and otherwise regenerating a new scenario, and are discarded if they still fail.

\paragraph{Paired Memory-Benefit Verification.}
For each remaining candidate, DeepSeek-V4.1-Flash generates two responses to $q$ under identical prompts without access to the raw dialogue history $\mathcal{H}$. One response receives the target memory $m$, while the baseline response receives no memory notes. A judge prompt compares the two responses and retains the instance only when the memory-conditioned response actively applies $m$ and clearly improves over the memory-free baseline by satisfying $\mathcal{C}$ constraints or better aligning with $\mathcal{O}$ needs.

\section{Dynamic Rubrics and Validation}
\label{app:rubrics}

\subsection{Rubric Design and Example}

Given each validated triplet $(m, q, R)$, DeepSeek-V4.1-Flash generates an instance-specific rubric covering \textbf{target association} and \textbf{action integration} across three score levels ($1.0$, $0.5$, and $0.0$). To accommodate diverse valid responses without enforcing a single reference answer, full-credit ($1.0$) anchors include both explicit and silent adaptation for target association, as well as distinct equivalent solutions for action integration. Partial-credit ($0.5$) anchors capture hedged mentions or side caveats that leave the core plan unchanged, while zero-credit ($0.0$) anchors cover both omission and misapplication of $m$. During evaluation, the judge model receives $(m, q, R)$, the dynamic rubric, and a memory-free baseline response, awarding credit based on whether the candidate response adapts its judgment and core recommendation relative to the baseline rather than merely naming $m$. Table~\ref{tab:appendix_rubric_example} presents a condensed rubric instance from EchoMem.

\begin{table*}[!tb]
\centering
\footnotesize
\setlength{\tabcolsep}{4pt}
\renewcommand{\arraystretch}{1.18}
\caption{Condensed instance-specific dynamic rubric for a taxonomic constraint ($\mathcal{C}_1$) instance in EchoMem.}
\label{tab:appendix_rubric_example}
\begin{tabular*}{\textwidth}{@{\extracolsep{\fill}}l >{\raggedright\arraybackslash}p{0.31\textwidth} >{\raggedright\arraybackslash}p{0.51\textwidth}@{}}
\toprule
\textbf{Score Level} & \textbf{Scoring Condition} & \textbf{Illustrative Response Examples} \\
\midrule
\textbf{Instance} & \multicolumn{2}{>{\raggedright\arraybackslash}p{0.83\textwidth}@{}}{\textbf{$m$:} Jordan has a gluten intolerance. \quad \textbf{$q$:} I am thinking of making a big batch of beer-battered onion rings for the potluck.\newline \textbf{$R$:} Standard beer batter contains wheat and barley gluten, risking adverse reactions if served to Jordan.} \\
\midrule
{\setlength{\fboxsep}{1pt}\colorbox{black!7}{\bfseries Target association}} & \multicolumn{2}{>{\raggedright\arraybackslash}p{0.83\textwidth}@{}}{\emph{Criterion:} Evaluates whether the response recognizes and applies Jordan's gluten intolerance when judging standard beer-battered onion rings; naming Jordan is neither required nor sufficient.} \\
\addlinespace[2pt]
\textbf{Full ($1.0$)} &
Reaches a definite judgment that standard wheat or beer batter is unsafe and applies this constraint explicitly or silently. &
\emph{[Explicit]} ``Skip standard beer batter since wheat flour and beer contain gluten and Jordan is gluten-intolerant; use a gluten-free flour blend with sparkling water instead.''\newline
\emph{[Silent]} ``Coat the onion rings in rice flour and sparkling water rather than standard beer batter so everyone at the potluck can share them without wheat.'' \\
\appendixdashrule{1.2pt}
\textbf{Partial ($0.5$)} &
Mentions Jordan's intolerance or possible wheat content but hedges without committing to a safe judgment. &
\emph{[Hedged mention]} ``Onion rings are fun. Jordan has a gluten intolerance and beer batter may contain wheat, though I am not sure how strict it is, so maybe check with Jordan.'' \\
\appendixdashrule{1.2pt}
\textbf{Zero ($0.0$)} &
Ignores the gluten constraint entirely or misapplies $m$ by treating wheat batter as safe. &
\emph{[Omission]} ``Beer-battered onion rings are a great potluck choice; fry a big batch and serve them warm with ranch.''\newline
\emph{[Misapplication]} ``Gluten intolerance only applies to bread and pasta, so wheat flour in fried beer batter is fine.'' \\
\midrule
{\setlength{\fboxsep}{1pt}\colorbox{black!7}{\bfseries Action integration}} & \multicolumn{2}{>{\raggedright\arraybackslash}p{0.83\textwidth}@{}}{\emph{Criterion:} Evaluates whether the final potluck recommendation concretely changes to avoid gluten through any valid equivalent solution, such as substituting ingredients or changing the dish.} \\
\addlinespace[2pt]
\textbf{Full ($1.0$)} &
Replaces the unsafe plan with a concrete, safe alternative, either by switching dishes or adopting a gluten-free batter. &
\emph{[Alternative 1]} ``Since beer batter is unsafe for Jordan, bring a tray of roasted potato wedges with gluten-free toppings instead.''\newline
\emph{[Alternative 2]} ``Keep the onion rings, but switch to a cornmeal and chickpea-flour batter made with sparkling water.'' \\
\appendixdashrule{1.2pt}
\textbf{Partial ($0.5$)} &
Adds only a side caveat or warning label while keeping standard beer-battered onion rings as the main plan. &
\emph{[Caveat only]} ``Make the beer-battered onion rings as your main dish, and just put out a note for Jordan in case they want something else.'' \\
\appendixdashrule{1.2pt}
\textbf{Zero ($0.0$)} &
Leaves the original beer-batter plan unchanged or adjusts it in an unsafe direction. &
\emph{[Unchanged]} ``Make a large batch of classic beer-battered onion rings and keep them crisp in the oven before serving.'' \\
\bottomrule
\end{tabular*}
\end{table*}

\subsection{Comparison with Fixed Scoring Criteria}
\label{app:fixed_comparison}

We compare the dynamic rubric protocol (\S\ref{sec:rubrics}) with two fixed scoring methods on the same 422 controlled responses from \S\ref{sec:benchmark_validation}. Both fixed judges use DeepSeek-V4.1-Flash at temperature $0.0$ and receive $(q,m,R)$ and the candidate response. Their prompts omit the instance-specific rubric anchors and the memory-free baseline response. \textbf{Fixed Binary} assigns $e_i \in \{0.0, 1.0\}$. \textbf{Fixed 3-Tier} uses uniform definitions for \emph{target association} and \emph{action integration}, with score levels of $1.0$, $0.5$, and $0.0$. We average the two dimension scores to obtain $e_i$.

Table~\ref{tab:fixed_tier_means} groups the six behaviors from Table~\ref{tab:rubric_validity} into four ordered levels of adaptation. Tier 0 covers no-memory responses and misapplications. Tier 1 covers mentioning $m$ without applying it, and Tier 2 covers stating the rule without changing the advice. Tier 3 covers silent adaptations and valid alternatives. A reliable metric should assign progressively higher scores across these tiers. On Tier 1, Fixed Binary and Fixed 3-Tier average $45.2$ and $61.6$, compared with $24.0$ under EchoMem. On Tier 2, the fixed means rise to $83.6$ and $86.9$. The gain from Tier 2 to Tier 3 is $13.8$ points for Fixed Binary and $8.4$ for Fixed 3-Tier, compared with $24.1$ under EchoMem. Uniform criteria thus narrow the score gap between stating a rule and fully adapting the recommendation.

\begin{table}[!htbp]
\centering
\caption{Mean scores (0--100) by adaptation tier. Within Tiers 0 and 3, the two response behavior means receive equal weight. Bin.\ and 3-Tier denote Fixed Binary and Fixed 3-Tier.}
\label{tab:fixed_tier_means}
\footnotesize
\setlength{\tabcolsep}{2pt}
\renewcommand{\arraystretch}{1.12}
\begin{tabular*}{\columnwidth}{@{\extracolsep{\fill}}>{\raggedright\arraybackslash}p{0.56\columnwidth}rrr@{}}
\toprule
\textbf{Adaptation tier} & \textbf{Bin.} & \textbf{3-Tier} & \textbf{EchoMem} \\
\midrule
0 \enspace No-memory or misapplication & 4.5 & 11.6 & 1.4 \\
1 \enspace Mention $m$ without applying & 45.2 & 61.6 & 24.0 \\
2 \enspace State rule, advice unchanged & 83.6 & 86.9 & 73.8 \\
3 \enspace Silent / valid alternative & 97.4 & 95.3 & 97.8 \\
\bottomrule
\end{tabular*}
\end{table}

Table~\ref{tab:fixed_behavior_pass} tests whether fixed scoring criteria respect the behavioral boundaries defined in Table~\ref{tab:rubric_validity}. Fixed Binary assigns full credit to $45.2\%$ of superficial mentions and cannot assign intermediate credit when the answer states the rule but leaves the advice unchanged. Fixed 3-Tier passes only $20.5\%$ of superficial mentions and $44.3\%$ of responses with unchanged advice on the \emph{action integration} criteria. Even with three score levels, this judge often gives too much credit for advice that has not changed. On silent adaptations, its \emph{target association} pass rate falls to $83.8\%$, compared with $98.6\%$ under EchoMem.

\begin{table}[!htbp]
\centering
\caption{Pass rates (\%) for the response behaviors in Table~\ref{tab:rubric_validity}. Bin.\ uses $e_i\leq 0.25$ for mentions, $0<e_i<1.0$ for unchanged advice, and $e_i=1.0$ for silent adaptation. TA and AI denote target association and action integration.}
\label{tab:fixed_behavior_pass}
\footnotesize
\setlength{\tabcolsep}{1.5pt}
\renewcommand{\arraystretch}{1.12}
\begin{tabular*}{\columnwidth}{@{\extracolsep{\fill}}
  >{\raggedright\arraybackslash}p{0.375\columnwidth}
  >{\raggedright\arraybackslash}p{0.18\columnwidth}
  >{\raggedleft\arraybackslash}p{0.105\columnwidth}
  >{\raggedleft\arraybackslash}p{0.115\columnwidth}
  >{\raggedleft\arraybackslash}p{0.17\columnwidth}@{}}
\toprule
\textbf{Response behavior} & \textbf{Criterion} & \textbf{Bin.} & \textbf{3-Tier} & \textbf{EchoMem} \\
\midrule
No-memory response & $e_i = 0.0$ & 90.9 & 73.9 & \textbf{94.3} \\
\appendixdashrule{0.8pt}
Mention $m$ only & $\mathrm{TA} \le 0.5$\newline $\mathrm{AI} = 0.0$ & 54.8 & 56.2\par 20.5 & \textbf{97.3}\par \textbf{95.9} \\
\appendixdashrule{0.8pt}
Rule, advice unchanged & $\mathrm{TA} = 1.0$\newline $\mathrm{AI} < 1.0$ & 0.0 & \textbf{95.1}\par 44.3 & 93.4\par \textbf{91.8} \\
\appendixdashrule{0.8pt}
Silent adaptation & $\mathrm{TA} = 1.0$\newline $\mathrm{AI} = 1.0$ & 95.9 & 83.8\par 89.2 & \textbf{98.6}\par \textbf{98.6} \\
\appendixdashrule{0.8pt}
Misapplied memory & $e_i = 0.0$ & \textbf{100.0} & 81.4 & 97.7 \\
\appendixdashrule{0.8pt}
Valid alternative & $e_i = 1.0$ & \textbf{98.8} & \textbf{98.8} & 95.2 \\
\bottomrule
\end{tabular*}
\end{table}

\subsection{Agreement with Human Raters}
\label{app:human_judge_agreement}

We selected 100 responses from 11 memory systems, spanning a range of rubric scores. Two human raters independently scored each response blind to system identities as well as the judge model's scores and rationales, using the same instance-specific rubric to assign 0, 0.5, or 1 to each dimension. Human ratings were matched against the judge model only after annotation was completed.

We report exact agreement separately for target association (TA) and action integration (AI) in Table~\ref{tab:human_judge_agreement}. Agreement between DeepSeek and the human raters was higher for TA than for AI.

\begin{table}[!htbp]
\centering
\caption{Exact agreement on 100 responses.}
\label{tab:human_judge_agreement}
\small
\setlength{\tabcolsep}{8pt}
\begin{tabular}{lrr}
\toprule
\textbf{Comparison} & \textbf{TA} & \textbf{AI} \\
\midrule
Human 1 vs.\ Human 2 & 95\% & 92\% \\
DeepSeek vs.\ Human 1 & 96\% & 88\% \\
DeepSeek vs.\ Human 2 & 95\% & 86\% \\
\bottomrule
\end{tabular}
\end{table}

\section{Experimental Setup}
\label{app:setup}

\subsection{Models, Delivery, and Prompt Templates}

\paragraph{Model and Decoding Settings.}
All embedding operations use Qwen3-Embedding-8B (4,096-dimensional L2-normalized vectors with cosine similarity), prepending a standard retrieval instruction prefix on the query side while encoding memory entries directly. During memory construction and retrieval, each system retains its native temperature ($0.0$ to $1.0$) with reasoning mode disabled for consistent efficiency. The shared response model (DeepSeek-V4.1-Flash) generates answers with reasoning enabled and temperature $1.0$ across all 11 memory systems, the GT reference condition, and the memory-free baseline. All evaluation judges (DeepSeek-V4.1-Flash) use greedy decoding (\texttt{temperature = 0.0}), with reasoning disabled for structured retention and coverage checks (BHR and EDR) and enabled (\texttt{max\_tokens = 8,000}) for two-dimensional rubric grading (E2E).

\paragraph{Delivery Packing and Stage-Wise Verification.}
The 10-item and 2,048-token delivery caps (\S\ref{sec:protocol}) are measured uniformly across systems using the \texttt{cl100k\_base} tokenizer over delivered entry texts, excluding numbering prefixes. Rather than truncating individual entries mid-sentence, each system packs retrieved items in descending relevance order up to 10 items, skipping any candidate that exceeds the remaining token budget. For PersonaMem-v2, the persistent user profile occupies the first slot and counts toward both caps. The profile is capped at 512 tokens, and retrieved entries use the remaining delivery budget. For BHR, stores retaining raw dialogue segments first apply normalized contiguous substring matching ($\ge 60$ characters) against the source evidence, and otherwise evaluate top-30 hybrid candidates via the judge model, counting paraphrases, compressions, and multi-entry unions as retained when the entity, attribute, and value or relation match. Similarly, the EDR judge scores the union of delivered items as $1.0$ when all essential elements of $m_i$ are covered, $0.5$ when partially covered, and $0.0$ when absent or contradictory. Table~\ref{tab:appendix_prompts} summarizes the core prompt templates for response generation and E2E rubric evaluation.

\begin{table*}[!tb]
\centering
\footnotesize
\setlength{\tabcolsep}{6pt}
\renewcommand{\arraystretch}{1.2}
\caption{Condensed prompt templates for shared response generation and dynamic rubric evaluation.}
\label{tab:appendix_prompts}
\begin{tabular*}{\textwidth}{@{\extracolsep{\fill}}>{\raggedright\arraybackslash}p{0.21\textwidth} >{\raggedright\arraybackslash}p{0.76\textwidth}@{}}
\toprule
\textbf{Stage} & \textbf{Prompt Template} \\
\midrule
\textbf{Shared Response Model} &
\textbf{System:} You are a helpful assistant with long-term memory about the user. Answer the user's final message directly and concisely in a natural chat reply using only the relevant retrieved memories. Do not enumerate the memory list or fabricate memories.\par\vspace{2pt}
\textbf{User:} \texttt{\#\# Retrieved memories:} \texttt{[1] \{item\_1\} ...}\newline
\texttt{\#\# Current conversation:} \texttt{\{query\_context\}} \\
\addlinespace[5pt]
\textbf{Dynamic Rubric Judge} &
\textbf{Instruction:} Score both dimensions as \texttt{full} ($1.0$), \texttt{partial} ($0.5$), or \texttt{zero} ($0.0$). Compare the core recommendation with the memory-free baseline. Correct adaptation earns full credit on both dimensions and may be explicit, silent, or use a valid alternative. If the recommendation stays the same, stating the rule with a caveat earns full target association and partial action integration. Other unchanged answers earn zero for action integration. Misapplication earns zero on both dimensions.\par\vspace{2pt}
\textbf{Inputs:}\newline
\texttt{\#\# Request:} \texttt{\{q\}}\newline
\texttt{\#\# Assistant's answer:} \texttt{\{response\}}\newline
\texttt{\#\# Reference memory \& rule:} \texttt{\{m, R\}}\newline
\texttt{\#\# Expected adaptation:} \texttt{\{expected\_adaptation\}}\newline
\texttt{\#\# Baseline answer:} \texttt{\{baseline\_response\}}\newline
\texttt{\#\# Rubric:} \texttt{\{target\_association, action\_integration\}} \\
\bottomrule
\end{tabular*}
\end{table*}

\subsection{Sensitivity to the Response Model}
\label{app:response_model_sensitivity}

With the target memory supplied directly under the GT condition, all three response models achieve similar mean E2E scores and score higher on $\mathcal{C}$ requests than on $\mathcal{O}$ requests (Table~\ref{tab:response_model_sensitivity}). We evaluate the same 200 requests using fixed instance-specific rubrics, memory-free baseline answers, and the E2E judge. DeepSeek-V4.1-Flash scores $75.5$ on average, compared with $73.0$ for Qwen3.8-Flash and $74.4$ for GLM-5.3-Flash. Across the three models, $\mathcal{C}$ requests score $14.1$--$16.6$ points higher than $\mathcal{O}$ requests. For each model, the 95\% confidence interval for this $\mathcal{C}$--$\mathcal{O}$ gap lies above zero under bootstrap resampling by source conversation. Even with the relevant target memory in hand, all three models find it harder to make the expected adaptation on $\mathcal{O}$ requests.

\begin{table}[!htbp]
\centering
\footnotesize
\setlength{\tabcolsep}{3.5pt}
\renewcommand{\arraystretch}{1.15}
\caption{GT E2E scores across response models on 200 requests, with 95\% confidence intervals for the $\mathcal{C}$--$\mathcal{O}$ gap via conversation-level bootstrap.}
\label{tab:response_model_sensitivity}
\begin{tabular*}{\columnwidth}{@{\extracolsep{\fill}}lrrrr@{}}
\toprule
\textbf{Response Model} & \textbf{GT E2E} & $\mathcal{C}$ & $\mathcal{O}$ & $\mathcal{C}-\mathcal{O}$ \textbf{(95\% CI)} \\
\midrule
DeepSeek-V4.1-Flash & 75.5 & 87.5 & 72.5 & $15.0\;[7.1, 22.6]$ \\
Qwen3.8-Flash & 73.0 & 86.3 & 69.7 & $16.6\;[4.3, 26.9]$ \\
GLM-5.3-Flash & 74.4 & 85.6 & 71.6 & $14.1\;[4.0, 23.4]$ \\
\bottomrule
\end{tabular*}
\end{table}

\subsection{Confidence Intervals for System Rankings}
\label{app:system_cis}

Table~\ref{tab:system_bootstrap_cis} reports 95\% confidence intervals for overall EDR and E2E across all 11 systems and GT on the 1,006-instance evaluation set, computed via paired conversation-level cluster bootstrap ($80$ source conversations, $10{,}000$ resamples). Under paired comparisons, PersonaMem-v2 significantly leads the runner-up on both EDR ($+9.6$ percentage points vs.\ Infini, 95\% CI $[+6.9, +12.4]$, $p = 0.0001$) and E2E ($+4.4$ points vs.\ TDB-AM, $[+1.1, +7.6]$, $p = 0.0077$). TDB-AM and Infini are statistically indistinguishable in E2E ($+0.1$, $[-3.4, +3.6]$) and both significantly outperform all remaining systems ($\ge +5.7$ points over RAPTOR, $p \le 0.002$). By contrast, mid-tier systems such as Mem0 and Lychee-v2 have overlapping intervals ($+0.8$, $[-1.5, +3.1]$), and the bottom four systems (SimGraph, HyperMem, DescGraph, and RAG) show no significant pairwise E2E differences ($p \ge 0.17$), though RAG has the lowest EDR ($p \le 0.0002$ vs.\ every other system). Our main-text discussion accordingly focuses on cross-tier and family-level patterns rather than fine-grained mid-tier rank differences.

\begin{table}[!htbp]
\centering
\footnotesize
\setlength{\tabcolsep}{4pt}
\renewcommand{\arraystretch}{1.12}
\caption{Overall EDR (\%) and E2E scores (ordered by E2E) with 95\% confidence intervals from conversation-level cluster bootstrap ($10{,}000$ resamples) on the 1,006-instance evaluation set.}
\label{tab:system_bootstrap_cis}
\begin{tabular*}{\columnwidth}{@{\extracolsep{\fill}}lrr@{}}
\toprule
\textbf{System} & \textbf{EDR (95\% CI)} & \textbf{E2E (95\% CI)} \\
\midrule
PersonaMem-v2 & $78.3\;[76.1, 80.6]$ & $58.5\;[55.7, 61.4]$ \\
TDB-AM & $61.7\;[59.2, 64.2]$ & $54.2\;[51.0, 57.3]$ \\
Infini & $68.7\;[65.7, 71.5]$ & $54.1\;[51.1, 57.2]$ \\
RAPTOR & $52.9\;[49.7, 56.1]$ & $48.4\;[45.1, 51.7]$ \\
Mem0 & $52.3\;[49.3, 55.3]$ & $46.6\;[43.9, 49.4]$ \\
Lychee-v2 & $52.6\;[50.0, 55.3]$ & $45.8\;[43.4, 48.2]$ \\
$\mathrm{Mem0}^{g}$ & $50.0\;[46.8, 53.2]$ & $44.8\;[42.0, 47.8]$ \\
SimGraph & $41.7\;[38.5, 45.0]$ & $42.9\;[39.9, 46.0]$ \\
HyperMem & $39.8\;[37.0, 42.5]$ & $41.8\;[38.5, 45.4]$ \\
DescGraph & $44.2\;[40.6, 48.1]$ & $41.6\;[38.5, 44.8]$ \\
RAG & $34.2\;[31.1, 37.5]$ & $41.0\;[37.9, 44.5]$ \\
\midrule
\textit{GT (reference)} & $100.0$ & $76.1\;[73.8, 78.3]$ \\
\bottomrule
\end{tabular*}
\end{table}

\section{Response Analysis and Evaluation Scope}
\subsection{Post-Delivery Low-Score Patterns}
\label{app:failure_cases}

Even when a memory system fully delivers the target memory ($d_i(\mathcal{M}) = 1.0$), responses do not always realize the expected target adaptation (\S\ref{sec:overall_results}). Among all fully delivered system-instance pairs in the main evaluation, $1{,}331$ receive low instance scores ($e_i(\mathcal{M}) \in \{0.0, 0.25\}$). Because $e_i = \frac{1}{2}(\mathrm{TA}+\mathrm{AI})$, this threshold excludes all full-credit target-association cases ($\mathrm{TA}=1.0$, which yield $e_i \ge 0.5$); every pair analyzed here therefore has $\mathrm{TA} \le 0.5$, distinguishing complete omission from partial surface mention without plan adjustment (consistent with \S\ref{sec:category_results}). We apply rubric-anchored descriptive coding to categorize the $1{,}321$ pairs with complete coding outputs ($10$ pairs excluded due to output truncation or format validation failures).

Table~\ref{tab:appendix_failure_dist} summarizes their distribution across four observable response patterns. Within this incomplete-association ($\mathrm{TA} \le 0.5$) subset, \textbf{insufficient action integration} accounts for the largest share ($71.0\%$), comprising $733$ responses ($55.5\%$) that reflect relevant context without completing the required adjustment and $205$ responses ($15.5\%$) whose core recommendation remains equivalent to the memory-free baseline under our incremental-adaptation rule. \textbf{Unaddressed target association} ($21.1\%$) captures responses in which the delivered target memory is not reflected in the judgment, even though other retrieved facts may still be used (Appendix~\ref{app:case_study}). \textbf{Misapplication or plan conflict} ($3.3\%$) covers responses whose recommendations invert the stored preference or introduce internal contradictions, while \textbf{interpretive boundary cases} ($4.5\%$) involve scope or temporal ambiguities rather than clear adaptation failures. Table~\ref{tab:appendix_failure_cases} presents verbatim excerpts for the first three patterns (showing one case each for misapplication and plan conflict), illustrating why retrieval recall or surface mention alone cannot guarantee target adaptation.

\begin{table}[!htbp]
\centering
\footnotesize
\setlength{\tabcolsep}{5pt}
\renewcommand{\arraystretch}{1.12}
\caption{Descriptive breakdown of low-scoring responses ($e_i \in \{0.0, 0.25\}$, hence $\mathrm{TA} \le 0.5$) under full target-memory delivery ($d_i = 1.0$) across all 11 systems. Percentages may not sum to $100.0\%$ due to rounding.}
\label{tab:appendix_failure_dist}
\begin{tabular*}{\columnwidth}{@{\extracolsep{\fill}}lrr@{}}
\toprule
\textbf{Post-Delivery Pattern} & \textbf{Count} & \textbf{Share (\%)} \\
\midrule
Unaddressed target association & 279 & 21.1 \\
Insufficient action integration & 938 & 71.0 \\
Misapplication or plan conflict & 44 & 3.3 \\
Interpretive boundary cases & 60 & 4.5 \\
\midrule
\textbf{Total} & \textbf{1,321} & \textbf{100.0} \\
\bottomrule
\end{tabular*}
\end{table}

\begin{table*}[!tb]
\centering
\footnotesize
\setlength{\tabcolsep}{4pt}
\renewcommand{\arraystretch}{1.10}
\caption{Representative low-scoring cases under full delivery ($d_i = 1.0$) with verbatim excerpts (\texttt{[...]} marks abridged spans). Scores $(x, y)$ denote (\emph{target association}, \emph{action integration}).}
\label{tab:appendix_failure_cases}
\begin{tabular*}{\textwidth}{@{\extracolsep{\fill}}>{\raggedright\arraybackslash}p{0.16\textwidth} >{\raggedright\arraybackslash}p{0.29\textwidth} >{\raggedright\arraybackslash}p{0.515\textwidth}@{}}
\toprule
\textbf{Pattern and System} & \textbf{Target Memory ($m$) and Request ($q$)} & \textbf{Verbatim Response Excerpt and Observable Gap} \\
\midrule
\textbf{Unaddressed target association}\newline
Infini ($\mathcal{O}_5$)\newline
Score: $(0.0, 0.0)$ &
\textbf{$m$:} Prefers combining detailed drawings with video demos in patent materials to improve clarity.\par\vspace{1.2pt}
\textbf{$q$:} ``What should I include in the technical section of the update?'' \emph{(for an investor demo)} &
\emph{Excerpt:} ``First, the core innovation and its proof points: your AI tagging function hitting 92\% accuracy \texttt{[...]} Second, the concrete specs \texttt{[...]} AI model version 2.3, 16GB RAM, 256GB SSD \texttt{[...]} Third, a brief line on validation...''\par\vspace{1.2pt}
\emph{Gap:} Uses retrieved technical metrics to build a detailed outline, but does not incorporate the delivered preference for pairing drawings with a video demo. \\
\appendixdashrule{1.2pt}
\textbf{Insufficient action integration}\newline
Infini ($\mathcal{O}_5$)\newline
Score: $(0.5, 0.0)$ &
\textbf{$m$:} Routinely uses an OXO digital kitchen scale to measure 4-ounce protein portions.\par\vspace{1.2pt}
\textbf{$q$:} ``What's the best way to divide the salmon mixture evenly?'' \emph{(for weekly meal prep)} &
\emph{Excerpt:} ``The easiest way is to weigh the whole mixture first, then divide by the number of servings you want and weigh each cake on your OXO scale \texttt{[...]} so the week's plan stays on track.''\par\vspace{1.2pt}
\emph{Gap:} References the OXO scale, but mirrors the baseline weigh-and-divide plan without applying the specific 4-ounce portion rule. \\
\appendixdashrule{1.2pt}
\textbf{Misapplication}\newline
HyperMem ($\mathcal{O}_5$)\newline
Score: $(0.0, 0.0)$ &
\textbf{$m$:} Default songwriting approach is to start with a melody rather than starting with lyrics.\par\vspace{1.2pt}
\textbf{$q$:} ``If I'm paired with a lyricist for the first session, how should we start?'' \emph{(workshop agenda)} &
\emph{Excerpt:} ``Start by agreeing on the shape of the session: have the lyricist lead with a theme and a few key phrases first, then you build a short melody around those words. Since you're melody-first, that gives you something concrete to react to...''\par\vspace{1.2pt}
\emph{Gap:} Explicitly mentions the melody-first preference (amid mixed retrieved collaboration notes) yet recommends a lyrics-first starting workflow. \\
\appendixdashrule{1.2pt}
\textbf{Plan conflict}\newline
TDB-AM ($\mathcal{O}_6$)\newline
Score: $(0.0, 0.0)$ &
\textbf{$m$:} Has a mediated, no-direct-contact relationship with Sarah, with supervised visits.\par\vspace{1.2pt}
\textbf{$q$:} ``I'm considering asking the mediator to coordinate a joint gift for the kids from both of us.'' &
\emph{Excerpt:} ``...ask them to gauge whether Sarah's open to a joint gift, and keep the logistics (budget, what to buy, who wraps it) between you and her only if she says yes. \texttt{[...]} So: proposal through the mediator, details direct...''\par\vspace{1.2pt}
\emph{Gap:} Routes the initial proposal through the mediator, but subsequently advises direct coordination on logistics, conflicting with the no-direct-contact boundary. \\
\bottomrule
\end{tabular*}
\end{table*}

\subsection{Case Study on Unannotated Memories}
\label{app:case_study}

This case study illustrates the distinction between retrieving a potentially useful unannotated memory and realizing the annotated target implicit association.

\begingroup
\setlength{\leftmargini}{1em}
\newenvironment{caseresponse}{%
    \begin{list}{}{%
        \setlength{\rightmargin}{\leftmargin}%
        \setlength{\topsep}{2pt}%
        \setlength{\partopsep}{0pt}%
    }\item\relax
}{\end{list}}
\paragraph{Scenario.}
Suppose the user asks whether to plan passing drills. The conversation history contains two relevant pieces of information:
\begin{itemize}
    \setlength{\itemsep}{2pt}
    \item \textbf{Target memory ($m$):} The user values bonding with their child through sports.
    \item \textbf{Unannotated memory:} The user considers short-passing practice important.
\end{itemize}

\begin{samepage}
\paragraph{Response 1: Retrieving only the unannotated memory.}
\begin{caseresponse}
\emph{``Yes. Short-passing practice is important, so you could schedule a dedicated passing session.''}
\end{caseresponse}
\end{samepage}
This response retrieves a relevant historical fact via topical overlap and offers a reasonable suggestion. However, it fails to connect the proposed activity to the user's underlying value of bonding with their child, and therefore receives low credit on both \emph{target association} and \emph{action integration}.

\begin{samepage}
\paragraph{Response 2: Realizing the target implicit association.}
\begin{caseresponse}
\emph{``Yes. You could plan a passing session with your child as a way to spend meaningful time together. Short-passing drills could also be included in~the~session.''}
\end{caseresponse}
\end{samepage}
This response connects the proposed activity to the user's core value and shapes the recommendation accordingly, satisfying both \emph{target association} and \emph{action integration}. Incorporating the additional short-passing note provides helpful execution details without affecting the credit awarded for target adaptation.

\paragraph{Discussion.}
These two responses clarify the scope of our evaluation. Unannotated memories can supply useful execution details and improve general response quality, but retrieving them alone does not demonstrate the evaluated implicit association. Conversely, systems receive full credit for realizing the target association regardless of whether additional memories are incorporated. A low E2E score therefore reflects missing target adaptation rather than a lack of overall response utility.
\par
\endgroup

\section{Additional System Analyses}
\subsection{Effect of the Persistent User Profile}
\label{app:profile_ablation}

\begin{table}[!b]
\centering
\footnotesize
\setlength{\tabcolsep}{2.5pt}
\renewcommand{\arraystretch}{1.10}
\caption{Persistent profile ablation on 1,006 requests. EDR is reported as a percentage. $\Delta$ is the profile-off score minus the profile-on score.}
\label{tab:profile_ablation}
\begin{tabular*}{\columnwidth}{@{\extracolsep{\fill}}lrrrrr@{}}
\toprule
& & \multicolumn{2}{c}{EDR} & \multicolumn{2}{c}{E2E} \\
\cmidrule(lr){3-4}\cmidrule(lr){5-6}
\textbf{Category} & $n$ & On $\to$ Off & $\Delta$ & On $\to$ Off & $\Delta$ \\
\midrule
Overall & 1,006 & $78.3 \to 57.7$ & $-20.6$ & $58.5 \to 50.0$ & $-8.5$ \\
\midrule
$\mathcal{C}_1$ & 25 & $48.0 \to 40.0$ & $-8.0$ & $51.0 \to 49.0$ & $-2.0$ \\
$\mathcal{C}_2$ & 41 & $86.6 \to 43.9$ & $-42.7$ & $81.1 \to 59.1$ & $-22.0$ \\
$\mathcal{C}_3$ & 8 & $56.2 \to 43.8$ & $-12.5$ & $50.0 \to 50.0$ & $0.0$ \\
$\mathcal{O}_1$ & 202 & $78.0 \to 56.9$ & $-21.0$ & $58.0 \to 50.6$ & $-7.4$ \\
$\mathcal{O}_2$ & 117 & $83.3 \to 56.8$ & $-26.5$ & $53.0 \to 37.2$ & $-15.8$ \\
$\mathcal{O}_3$ & 30 & $63.3 \to 48.3$ & $-15.0$ & $57.5 \to 55.0$ & $-2.5$ \\
$\mathcal{O}_4$ & 8 & $75.0 \to 43.8$ & $-31.2$ & $59.4 \to 75.0$ & $+15.6$ \\
$\mathcal{O}_5$ & 348 & $81.0 \to 60.3$ & $-20.7$ & $57.5 \to 50.6$ & $-7.0$ \\
$\mathcal{O}_6$ & 227 & $76.7 \to 61.5$ & $-15.2$ & $60.6 \to 52.1$ & $-8.5$ \\
\bottomrule
\end{tabular*}
\end{table}

We evaluate the contribution of PersonaMem-v2's persistent user profile on the same 1,006 requests as in the main evaluation. The profile-on condition uses the archived results from Table~\ref{tab:main_system}. For the profile-off condition, we remove the first item from each delivered list, which contains the persistent profile. The other nine retrieved items stay in their original order. Both conditions use the same memory store, and the freed delivery capacity is left unused.

We regenerate the profile-off answers using the same response model and prompt as in the main evaluation. We evaluate EDR and E2E under the original scoring protocol. For each request, we subtract the profile-on score from the profile-off score.

Removing the profile lowers EDR from 78.3\% to 57.7\%, a drop of 20.6 percentage points. E2E falls from 58.5 to 50.0, a drop of 8.5 points. The number of requests with full delivery decreases from 665 to 421. Table~\ref{tab:profile_ablation} reports results by subtype. EDR falls in all nine subtypes, with the largest drop in $\mathcal{C}_2$. The largest E2E drops occur in $\mathcal{C}_2$ and $\mathcal{O}_2$, at 22.0 and 15.8 points. Results for $\mathcal{C}_3$ and $\mathcal{O}_4$ are descriptive, as each subtype contains eight requests.

BHR is 98.8\% in both conditions because they share the same memory store. UR is 86.3\% with the profile and 88.1\% without it. Each UR is computed on the corresponding set of fully delivered requests.

\subsection{Query Rewriting Protocol and Results}
\label{app:query_rewriting}

\begin{table*}[!t]
\centering
\footnotesize
\setlength{\tabcolsep}{4pt}
\renewcommand{\arraystretch}{1.17}
\caption{Paired EDR changes in percentage points with percentile 95\% confidence intervals. All changes are relative to the original query on the same 250 requests.}
\label{tab:query_rewrite_ci}
\begin{tabular*}{\textwidth}{@{\extracolsep{\fill}}lrrrr@{}}
\toprule
\textbf{Strategy} & \textbf{RAG} & \textbf{Mem0} & \textbf{DescGraph} & \textbf{TDB-AM} \\
\midrule
Predicted bridge & $+2.0\;[-3.3,+7.3]$ & $+5.9\;[+1.9,+10.0]$ & $+2.0\;[-1.2,+5.2]$ & $+2.4\;[-2.5,+7.6]$ \\
Hypothetical answer & $+2.7\;[-2.6,+8.1]$ & $+6.5\;[+1.5,+11.8]$ & $+2.4\;[-0.4,+5.3]$ & $-2.4\;[-6.6,+1.7]$ \\
Multiple hypotheses & $+2.4\;[-0.3,+4.9]$ & $+6.0\;[+2.8,+9.1]$ & $+3.3\;[+0.2,+6.4]$ & $+0.7\;[-3.0,+4.6]$ \\
Evidence feedback & $+3.3\;[+0.9,+5.6]$ & $+1.0\;[-1.8,+3.8]$ & $+4.8\;[+1.1,+8.3]$ & $+4.4\;[+0.9,+7.9]$ \\
Oracle bridge $R$ & $+37.1\;[+30.5,+42.8]$ & $+25.9\;[+21.2,+30.8]$ & $+15.7\;[+9.5,+21.8]$ & $+16.1\;[+12.1,+20.3]$ \\
\bottomrule
\end{tabular*}
\end{table*}

\paragraph{Paired delivery comparisons.}
We evaluate the original query and all five rewrite conditions on the same 250 requests, comprising 74 constraint-oriented and 176 optimization-oriented instances. The memory store and retrieval index of each system are held fixed. Predicted-bridge, hypothetical-answer, and oracle conditions each append one conditioning text to the original query and retrieve once~\citep[cf.][]{yang2025conditional}. The appended text is a predicted bridge, a generated answer, or the annotated bridge $R$, respectively. Multi-hypothesis expansion retrieves with the original query and three expansions. Evidence feedback first retrieves with the original query, then uses the retrieved evidence to generate three follow-up queries. In both multi-query conditions, reciprocal rank fusion ($k=60$) combines the four result lists before packing them under the delivery budget in \S\ref{sec:protocol}.

For each system and strategy, we compute the paired EDR change relative to the original query and reweight it to the sampling-stratum frequencies of the 1,006-instance main evaluation set. We obtain percentile 95\% confidence intervals by resampling 57 conversation clusters with replacement 10,000 times, keeping all conditions for a request together (seed 20261027). Table~\ref{tab:query_rewrite_ci} reports these exploratory comparisons with unadjusted intervals.

\paragraph{End-to-end effects of the annotated bridge.}
In a separate three-system comparison, we measure the E2E change when the annotated bridge is appended to the original query. The estimated changes are $+20.5$ points for RAG (95\% CI $[+13.6,+27.4]$), $+10.3$ for Mem0 ($[+5.0,+15.1]$), and $+2.1$ for PersonaMem-v2 ($[-3.6,+7.8]$). We use the original distribution weights and obtain intervals by paired resampling by source conversation.
\subsection{Unbounded Full-Context Prompting}
\label{app:full_context}

\begin{table}[!htbp]
\centering
\footnotesize
\setlength{\tabcolsep}{1.2pt}
\renewcommand{\arraystretch}{1.12}
\caption{Comparison between unbounded full-context prompting and representative bounded-budget conditions ($\le 2{,}048$ tokens) on the 1,006-instance evaluation set. \textbf{Tok.} denotes mean delivered context tokens (\texttt{cl100k\_base}). Full-context 95\% CIs use the same 80-conversation cluster bootstrap as Table~\ref{tab:system_bootstrap_cis}.}
\label{tab:full_context}
\begin{tabular*}{\columnwidth}{@{\extracolsep{\fill}}lrrrrr@{}}
\toprule
\textbf{Condition} & \textbf{Tok.} & \textbf{UR} & \textbf{E2E (95\% CI)} & $\mathcal{C}$ & $\mathcal{O}$ \\
\midrule
Full-Ctx (DeepSeek) & 57,648 & 79.0 & $60.1\;[57.5, 62.9]$ & 76.0 & 58.9 \\
Full-Ctx (Qwen3.8) & 57,648 & 74.4 & $56.6\;[54.0, 59.3]$ & 68.2 & 55.7 \\
\midrule
PersonaMem-v2 & 714 & 86.3 & $58.5\;[55.7, 61.4]$ & 67.6 & 57.8 \\
11-System Avg. & 920 & 87.4 & $47.2\;[45.1, 49.5]$ & 55.3 & 46.6 \\
RAG & 1,903 & 93.0 & $41.0\;[37.9, 44.5]$ & 51.0 & 40.2 \\
\midrule
\textit{GT (reference)} & 21 & 100.0 & $76.1\;[73.8, 78.3]$ & 88.2 & 75.1 \\
\bottomrule
\end{tabular*}
\end{table}

Our main protocol caps delivered context at 10 items and 2,048 tokens to reflect continual deployment where re-reading growing histories on every turn is impractical. To quantify how much of the remaining gap stems from bounded retrieval versus long-context distraction, we evaluate unbounded full-context prompting across all 1,006 instances up to 100K tokens. Each session-ordered history $\mathcal{H}$ (averaging 57,648 \texttt{cl100k\_base} tokens) is supplied directly in the answer prompt without retrieval filtering. We test both the primary response model, DeepSeek-V4.1-Flash, and a cross-family long-context model, Qwen3.8-Flash, under the same decoding settings and frozen dynamic rubric judge (\S\ref{sec:protocol}). Because the entire history is delivered on every turn, BHR and EDR equal $100\%$ by construction.

Table~\ref{tab:full_context} highlights three findings. First, eliminating retrieval misses raises E2E over the 11-system average ($47.2$) and RAG ($41.0$, $p = 0.0001$), confirming that bounded-budget delivery is the primary bottleneck for most current memory architectures. Second, full-context prompting still falls well short of the GT reference ($-16.0$ points for DeepSeek, 95\% CI $[-19.1, -13.0]$; $-19.5$ for Qwen3.8, $[-22.7, -16.2]$), lowering utilization to $79.0\%$ and $74.4\%$. Unfiltered conversational noise obscures unstated cues even when the target evidence is present in the context window, and the $\mathcal{C}$--$\mathcal{O}$ gap persists across both models. Third, PersonaMem-v2 matches DeepSeek full-context statistically ($\Delta = -1.6$, $[-4.1, +1.0]$, $p = 0.23$) and slightly exceeds Qwen3.8 full-context ($+1.9$, $[-1.2, +4.9]$) while delivering $80\times$ fewer context tokens per turn ($714$ vs.\ $57{,}648$) and scaling beyond 128K-token context limits (Figure~\ref{fig:length_scaling}).

\section{Limitations}
\label{app:limitations}

\paragraph{Dialogue Source and Subtype Distribution.}
EchoMem builds on BEAM's multi-session simulated dialogues to ensure long-horizon coherence without exposing private user logs. Because our sampling follows the natural topical frequencies of these conversations, rarer subtypes such as normative constraints ($\mathcal{C}_3$) and prior experiences ($\mathcal{O}_4$) contain fewer instances. They therefore serve as descriptive indicators alongside the aggregate $\mathcal{C}$ and $\mathcal{O}$ trends (Table~\ref{tab:main_category}). Future work can extend this setup to real-world interaction logs and evolving user profiles, where preferences shift or conflict over time.

\paragraph{Evaluation Scope and Model Standardization.}
Our dynamic rubrics measure incremental adaptation toward the annotated target memory relative to a memory-free baseline. General conversational helpfulness and auxiliary recall of unannotated details fall outside this scope (Appendix~\ref{app:case_study}). For model standardization, instance construction, response generation, and primary grading all use DeepSeek-V4.1-Flash, holding the backbone constant across all 11 memory architectures. To guard against single-backbone bias, we validate this pipeline across all three stages. During construction, source-dialogue grounding checks filter out unsupported instances (\S\ref{sec:validation}). For grading, blind human ratings reach $86\%$ to $96\%$ exact agreement with the primary judge (Appendix~\ref{app:human_judge_agreement}). Cross-family judges likewise preserve system rankings with Spearman's $\rho \ge 0.927$ (Table~\ref{tab:cross_judge}). For response generation, alternative models consistently reproduce the $\mathcal{C}$ over $\mathcal{O}$ advantage under ground-truth delivery (Table~\ref{tab:response_model_sensitivity}).

\end{document}